\documentclass{article}

\usepackage{arxiv}
\usepackage{iftex}
\ifPDFTeX\usepackage[utf8]{inputenc}\fi 
\usepackage[T1]{fontenc}    
\usepackage{hyperref}       
\usepackage{url}            
\usepackage{booktabs}       
\usepackage{amsfonts}       
\usepackage{nicefrac}       
\usepackage{microtype}      
\usepackage{lipsum}
\usepackage{graphicx}
\graphicspath{ {./images/} }

\usepackage{amsmath,amsfonts,bm}

\def\eqref#1{equation~\ref{#1}}

\def\1{\bm{1}}

\DeclareMathAlphabet{\mathsfit}{\encodingdefault}{\sfdefault}{m}{sl}
\SetMathAlphabet{\mathsfit}{bold}{\encodingdefault}{\sfdefault}{bx}{n}

\newcommand{\R}{\mathbb{R}}

\usepackage{natbib}
\usepackage{graphicx}
\usepackage{booktabs}
\usepackage{multirow}
\usepackage{amsmath,amssymb,amsfonts}
\usepackage{amsthm}
\usepackage{mathrsfs}
\usepackage[title]{appendix}
\usepackage{xcolor}
\usepackage{textcomp}
\usepackage{manyfoot}
\usepackage{algorithm}
\usepackage{algorithmicx}
\usepackage{algpseudocode}
\usepackage{listings}
\usepackage{float}
\usepackage{tikz}
\usetikzlibrary{positioning, arrows.meta}
\usepackage{adjustbox,lipsum}

\theoremstyle{plain}
\newtheorem{theorem}{Theorem}
\newtheorem{proposition}[theorem]{Proposition}%

\newtheorem{lemma}[theorem]{Lemma}%
\newtheorem{corollary}[theorem]{Corollary}%
\theoremstyle{definition}
\newtheorem{remark}{Remark}%

\newtheorem{definition}{Definition}%

\usepackage{enumitem}

\providecommand{\R}{\mathbb{R}}
\providecommand{\M}{\mathcal{M}}
\providecommand{\II}{\mathrm{II}}
\providecommand{\Ph}{\widehat P}
\providecommand{\botrule}{\bottomrule}
\definecolor{GDTblue}{HTML}{1F77B4}
\definecolor{GDTorange}{HTML}{FF7F0E}
\definecolor{GDTgrey}{HTML}{6B6B6B}
\tikzset{stage/.style={rectangle,rounded corners=3pt,draw=GDTblue,fill=GDTblue!8,thick,
         minimum height=11mm,text width=22mm,align=center,font=\scriptsize},
         io/.style={stage,draw=GDTgrey,fill=GDTgrey!8},
         outbox/.style={stage,draw=GDTorange,fill=GDTorange!10},
         arr/.style={-{Stealth[length=2.2mm]},thick,GDTgrey}}

\title{Geodesic Diffusion Tensor for Estimation of the \\ Local Riemannian Metric in Machine Learning}

\author{
 Alexandre Luis Magalh\~aes Levada\\
  Federal University of S\~ao Carlos\\
  13565-905, S\~ao Carlos-SP, Brazil\\
  \texttt{alexandre.levada@ufscar.br} \\
}

\begin{document}
\maketitle
\begin{abstract}
	Distances are the raw material of nearest-neighbour search, clustering, kernel methods
	and graph-based learning, yet the Euclidean distance between two data points can be badly
	misleading when the data lie on a curved, folded or non-uniformly sampled manifold. The object that tells us how to measure lengths and angles \emph{locally}, at each sample, is the Riemannian metric tensor. We present Geodesic Diffusion Tensor (GDT), a simple and scalable algorithm that estimates this tensor at every point of a dataset. GDT imagines a random walker that takes one short step from each sample and records the second moment of the step. Three design choices make this idea work on real data: steps are measured along shortest paths of a $k$-nearest-neighbour graph, so that they follow the data instead of cutting across folds; step probabilities are corrected by an $\alpha=1$ density normalization, so that densely sampled regions do not bias the estimate; and the reference point is excluded from its own neighbourhood. The algorithm needs one truncated Dijkstra search and one small singular value decomposition per sample, is embarrassingly 	parallel, and its cost grows only linearly with the ambient dimension. We explain, with simple arguments, why it works: the estimate does not depend on the sampling density, its systematic error is an explicit curvature term of order $h^2$, and it converges at explicit rates in which the ambient dimension enters only logarithmically. Experiments on synthetic manifolds, image manifolds in $\mathbb{R}^{1024}$ and handwritten digits confirm the theory down to its constants, show the advantages of GDT on folded manifolds and under non-uniform sampling, and identify its failure modes. A reference implementation is publicly available.
\end{abstract}

\section{Introduction}\label{sec:introduction}

\begin{figure}[t]
	\centering
	\includegraphics[width=\textwidth]{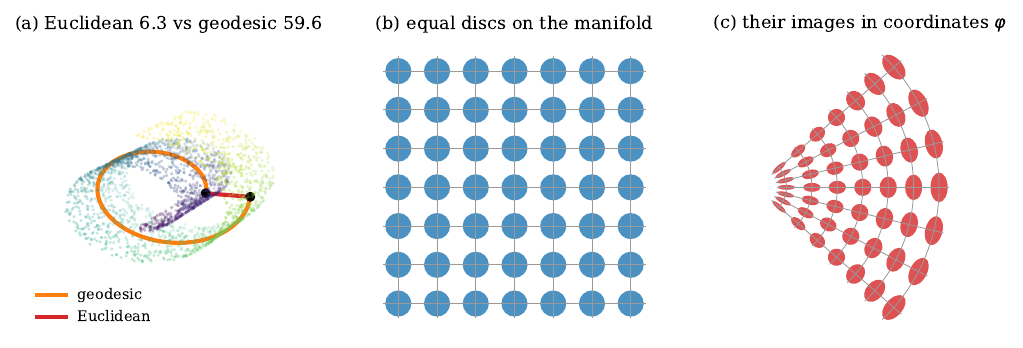}
	\caption{Why we need local rulers. (a) On the Swiss roll, two points on adjacent layers are close
		in $\R^3$ (red) but far apart along the data (orange). (b)--(c) A map $\varphi$ from a manifold to
		coordinates distorts geometry differently at each place: equal discs on the manifold become ellipses
		of different sizes, shapes and orientations. The metric tensor is exactly the information needed to
		undo this distortion locally.}
	\label{fig:motivation}
\end{figure}

Almost every machine learning algorithm needs to decide which data points are close to each
other. $k$-nearest-neighbour ($k$-NN) classifiers, $k$-means and hierarchical clustering, kernel
machines, label propagation and graph neural networks all start from a notion of distance, and
the default choice is the Euclidean one. Figure~\ref{fig:motivation}(a) shows why this default can
fail. On the \emph{Swiss roll}, a sheet of paper rolled up in $\R^3$, two points on adjacent
layers are close in a straight line but far apart for anyone who walks \emph{on} the sheet. An
algorithm that uses the Euclidean distance sees a shortcut that does not exist in the data.

This example is an instance of the \emph{manifold hypothesis}: although observations are recorded in
a high-dimensional space $\R^D$ (pixels, sensor readings, embeddings of a neural network), they
tend to concentrate near a smooth surface $\M$ of much lower intrinsic dimension $d\ll D$
\cite{fefferman2016testing,bengio2013representation}. Rotating images of an object, for example,
have thousands of pixels but only one degree of freedom, the angle. This hypothesis is the basis of
classical nonlinear dimensionality reduction, from ISOMAP \cite{tenenbaum2000global}, locally
linear embedding \cite{roweis2000nonlinear} and Laplacian eigenmaps \cite{belkin2003laplacian} to
diffusion maps \cite{coifman2006diffusion}, t-SNE \cite{vandermaaten2008visualizing} and UMAP
\cite{mcinnes2018umap}; see \cite{meila2024manifold} for a recent overview.

The geometry that matters is the geometry of $\M$, and it \emph{changes from place to place}: the
data can be stretched, compressed or bent in different ways in different regions. The
mathematical object that captures this local geometry is the \emph{Riemannian metric tensor}. At
each point, it is a small positive semi-definite matrix that says how long a short displacement is
and what angle two displacements form. Think of it as a \emph{local ruler} attached to every
sample. With these rulers one can measure distances along the data, compute volumes and curvature
\cite{lee2018introduction,little2017multiscale}, build Mahalanobis-type metrics for nearest-neighbour
methods \cite{weinberger2009distance,bellet2013survey,hauberg2012geometric}, analyse the latent
spaces of generative models \cite{arvanitidis2018latent}, and measure how much an embedding
distorts the data \cite{perraultjoncas2013nonlinear}.

\paragraph{How is the metric estimated today?}
The usual tool is \emph{local principal component analysis} (local PCA). Take the $k$ nearest
neighbours of a point, compute their covariance matrix, and use its leading eigenvectors as a basis
of the tangent space; the (pseudo-)inverse of the covariance is often used directly as a local
metric, for example in curvature estimators \cite{levada_mecuco}. Local PCA is well understood
\cite{singer2012vector,kaslovsky2014nonasymptotic,tyagi2013tangent,aamari2019nonasymptotic}, but it
has three practical weaknesses.
\begin{enumerate}
	\item \textbf{Folds.} Neighbourhoods are built with Euclidean distances. On a folded manifold the
	Euclidean ball around a point captures points of other layers (Figure~\ref{fig:pipeline}(b)), and
	the estimate mixes unrelated regions \cite{federer1959curvature,niyogi2008finding}.
	\item \textbf{Density.} The sampling density enters the estimate. In regions where the density
	changes, the neighbourhood is lopsided, and the estimated tensor mixes the geometry of $\M$ with the
	way the data happened to be sampled.
	\item \textbf{Scale.} The covariance has arbitrary units, it depends on $k$ and on the local
	spacing of the samples, and pointwise choices of $k$ produce irregular tensor fields.
\end{enumerate}

\paragraph{Our approach in one paragraph.}
We propose \emph{Geodesic Diffusion Tensor} (GDT). Picture a random walker sitting at a sample
$x_i$ that takes one short step to a neighbour $x_j$. If the step is short and follows the data,
the displacement $x_j-x_i$ lies (almost) in the tangent space, and the second-moment matrix of the
step, suitably normalized, \emph{is} the metric. GDT turns this picture into an algorithm with three
design choices, one per weakness above: (i) the length of a step is measured by the shortest path in
a $k$-NN graph, computed by a Dijkstra search truncated at the kernel radius, so that steps follow
the data and never jump across folds; (ii) the step probabilities are divided by an estimate of the
local density (the $\alpha=1$ normalization of diffusion maps \cite{coifman2006diffusion}), so that
dense regions do not attract the walker; (iii) the walker is not allowed to stay at $x_i$, and the
second moment is divided by a known kernel constant, which gives the tensor an absolute scale: its
tangent eigenvalues are close to $1$ whatever the kernel, the bandwidth or the units of the data.

\paragraph{Contributions.}
\begin{itemize}
	\item \textbf{An algorithm.} GDT (Algorithm~\ref{alg:GDT}, Listing~\ref{lst:GDT}) estimates, at every
	sample, a $D\times D$ metric tensor, a tangent basis and the local intrinsic dimension. It costs
	one truncated Dijkstra search and one rank-$d$ SVD per sample, is embarrassingly parallel and never
	forms a $D\times D$ matrix. The same construction applied to the coordinates of an embedding
	measures the distortion introduced by that embedding (Section~\ref{subsec:pushforward}).
	\item \textbf{Simple guarantees.} We prove three results, with intuitive proofs in the main text and
	complete proofs in the appendices: GDT does not depend on the sampling density
	(Theorem~\ref{thm:density}); its systematic error is an explicit curvature term of order $h^2$
	(Theorem~\ref{thm:bias}); and it is uniformly consistent, with an error that depends on the ambient
	dimension only through $\log D$ (Theorem~\ref{thm:consistency}).
	\item \textbf{A thorough empirical study.} The predicted constants are observed within a few percent;
	GDT is robust to folds and to non-uniform sampling where Euclidean estimators fail, it beats local
	PCA on image manifolds in $\R^{1024}$, and it improves tangent-distance classification of handwritten
	digits. We also report where it fails (ambient noise in high dimension, very high intrinsic
	dimension) and give practical recommendations.
\end{itemize}

\paragraph{Related work.}
\emph{Manifold learning and graph Laplacians.} Spectral methods such as Laplacian and Hessian eigenmaps
\cite{belkin2003laplacian,donoho2003hessian}, local tangent space alignment \cite{zhang2004principal}
and diffusion maps \cite{coifman2006diffusion} build global embeddings from local neighbourhoods. Their
theory, the convergence of graph Laplacians to the Laplace--Beltrami operator, is now understood from
pointwise consistency \cite{hein2007graph,singer2006graph,belkin2008towards} to spectral convergence
with rates \cite{garciatrillos2020error,calder2022improved}. GDT borrows two ideas from this line of
work, the $\alpha$-normalization that removes the density at the level of operators
\cite{coifman2006diffusion,berry2016variable} and the use of graph geodesics
\cite{tenenbaum2000global,bernstein2000graph}, but uses them for a different, \emph{pointwise} object.
\emph{Tangent spaces and local metrics.} Local PCA and its kernel-weighted variants converge to the
tangent projector \cite{singer2012vector,cheng2013local,wu2018think,kaslovsky2014nonasymptotic}; all use
Euclidean neighbourhoods, and their leading term depends on the density. The metric can also be
extracted from graph Laplacians \cite{perraultjoncas2013nonlinear} or from local kernels
\cite{berry2016local}, which requires a global eigendecomposition. Metric learning
\cite{weinberger2009distance,bellet2013survey} learns distances from labels; GDT is unsupervised and
can be used as a geometric prior for it. For textbook background on Riemannian geometry, see
\cite{docarmo1992riemannian,lee2018introduction}.

\paragraph{Organization.}
Section~\ref{sec:background} explains what a metric tensor is and the key idea behind GDT.
Section~\ref{sec:algorithm} presents the algorithm step by step, with pseudocode, code, cost and
parameter choices. Section~\ref{sec:theory} explains why it works. Section~\ref{sec:experiments}
reports the experiments, Section~\ref{sec:applications} discusses downstream machine learning applications, and Section~\ref{sec:conclusion} concludes. Appendices~\ref{app:geometry}--\ref{app:practical} contain the geometric background, all auxiliary results and the full proofs.

\section{Background: what a metric tensor is and how to estimate it}\label{sec:background}

\subsection{From the Euclidean norm to a local ruler}\label{subsec:ruler}

The squared length of a displacement $v\in\R^d$ is $|v|^2=v^{\top}v=v^{\top}Iv$. Replacing the
identity by a symmetric positive definite matrix $G$ gives a new way of measuring,
\[
|v|_G^2=v^{\top}Gv .
\]
With $G=\mathrm{diag}(4,1)$, for instance, $|(1,0)|_G=2$ and $|(0,1)|_G=1$: moving horizontally costs
twice as much as moving vertically, and the unit ball $\{v:v^{\top}Gv\le1\}$ is an ellipse instead
of a circle. The eigenvectors of $G$ are the principal directions of stretching and the eigenvalues
say by how much each direction is stretched; the unit ball has semi-axes $1/\sqrt{\lambda_r}$.

A \emph{metric tensor} assigns such a matrix $G(p)$ to every point $p$ of a space. It measures
short displacements from $p$, $\mathrm{length}^2(\Delta)\approx\Delta^{\top}G(p)\Delta$, and the
length of a curve is obtained by summing small pieces,
$L(\gamma)=\int_0^1\sqrt{\dot\gamma(t)^{\top}G(\gamma(t))\dot\gamma(t)}\,dt\approx\sum_k
\sqrt{\Delta_k^{\top}G_k\Delta_k}$. This is how a GPS computes the length of a route on a curved
Earth from a sequence of local measurements.

\subsection{Manifolds, tangent spaces and coordinates}\label{subsec:manifolds}

Let $\M\subset\R^D$ be a smooth $d$-dimensional manifold. Near each point $x$, $\M$ looks like a
$d$-dimensional plane, the \emph{tangent space} $T_x\M$; the directions orthogonal to it form the
\emph{normal space} $N_x\M$. We write $P_x$ for the $D\times D$ orthogonal projector onto
$T_x\M$. Two descriptions of the metric will be useful.

\paragraph{The metric in ambient coordinates.}
If we measure lengths on $\M$ with the Euclidean ruler of $\R^D$ (the \emph{induced metric}), a
tangent vector $v$ has length $|v|$, and for an arbitrary $v\in\R^D$ only its tangent part counts:
$|P_xv|^2=v^{\top}P_xv$. Thus, in ambient coordinates, \emph{the metric tensor at $x$ is the projector
	$P_x$}: a rank-$d$ matrix with eigenvalue $1$ on tangent directions and $0$ on normal directions. This
is the target of GDT. Estimating $P_x$ gives at once the tangent space (its range), the intrinsic
dimension (its rank) and the metric.

\paragraph{The metric in the coordinates of an embedding.}
In practice we often work with low-dimensional coordinates $\varphi(x)\in\R^s$ produced by an
embedding algorithm (ISOMAP, diffusion maps, an autoencoder). These coordinates distort geometry
(Figure~\ref{fig:motivation}(b)--(c)). In the simplest case, a linear map $\varphi=Ax$ with $A$
invertible, $\Delta x=A^{-1}\Delta\varphi$ and the true squared length written in the new
coordinates is
\[
|\Delta x|^2=\Delta\varphi^{\top}\underbrace{(AA^{\top})^{-1}}_{G}\Delta\varphi .
\]
For a nonlinear map, $A$ is replaced by the Jacobian $d\varphi_x$, which changes from point to point.
The matrix $H=d\varphi\,d\varphi^{\top}$ is called the \emph{cometric} (or dual metric), and the
metric is its (pseudo-)inverse \cite{perraultjoncas2013nonlinear}. The difficulty is that neither
$\M$, nor $P_x$, nor $d\varphi_x$ is known: we only have samples.

\subsection{The key idea: the metric is the second moment of a short random step}\label{subsec:keyidea}

Suppose we pick a random neighbour $y$ of $x$ on $\M$ with a radial kernel of bandwidth $h$, so that
the step $u\in T_x\M$ (in local coordinates) is isotropic. By symmetry its second moment is a
multiple of the identity, $\mathbb{E}[uu^{\top}]=c_Kh^2I_d$, where $c_K$ is a constant that depends
only on the kernel profile (we compute it below). If $h$ is small, the displacement in $\R^D$ is
almost the tangent vector itself, $y-x\approx u$, so
\begin{equation}\label{eq:keyidea}
	\frac{1}{c_Kh^2}\,\mathbb{E}\big[(y-x)(y-x)^{\top}\big]\;\approx\;P_x .
\end{equation}
And if we record the displacements of an embedding, $\varphi(y)-\varphi(x)\approx d\varphi_x(y-x)$,
the same computation returns the cometric:
\begin{equation}\label{eq:keyidea-push}
	\frac{1}{c_Kh^2}\,\mathbb{E}\big[(\varphi(y)-\varphi(x))(\varphi(y)-\varphi(x))^{\top}\big]\;\approx\;d\varphi_x\,P_x\,d\varphi_x^{\top} .
\end{equation}
\emph{Estimating the metric reduces to estimating a local second moment of neighbour displacements.}
Equation~\eqref{eq:keyidea} also explains why inverse local covariances act as local metrics
\cite{levada_mecuco}. Everything else in GDT exists to make this estimate accurate on real data,
where we do not know which neighbours lie ``on the manifold'', the density is not uniform, and the
manifold is curved.

\paragraph{The kernel constants.}
For a kernel profile $K:[0,\infty)\to[0,\infty)$ define
\begin{equation}\label{eq:moments}
	m_0=\int_{\R^d}K(|v|^2)\,dv,\qquad m_2=\frac1d\int_{\R^d}|v|^2K(|v|^2)\,dv,\qquad
	m_4=\frac{1}{d(d+2)}\int_{\R^d}|v|^4K(|v|^2)\,dv,
\end{equation}
$c_K=m_2/m_0$ and $\rho_K=m_4/m_2$. The constant $c_K$ is the variance of one coordinate of the
normalized kernel, which is why the estimator is divided by $c_Kh^2$; $\rho_K$ appears in the bias.
These two numbers are the only features of the kernel that matter. For the profile used throughout
the paper,
\begin{equation}\label{eq:kernel}
	K(t)=(1-t)_+,\qquad c_K=\frac{1}{d+4},\qquad \rho_K=\frac{1}{d+6},
\end{equation}
by a short integration in polar coordinates, so nothing has to be computed numerically.

\subsection{Three pitfalls and three remedies}\label{subsec:pitfalls}

Applying \eqref{eq:keyidea} naively to data runs into three problems, summarized in
Table~\ref{tab:pitfalls}.

\begin{table}[t]
	\caption{What goes wrong with a naive local second moment, how GDT fixes it, and where the fix is
		justified.}\label{tab:pitfalls}
	\centering\footnotesize
	\begin{tabular}{@{}p{0.26\textwidth}p{0.36\textwidth}p{0.3\textwidth}@{}}
		\toprule
		Pitfall & Remedy in GDT & Guarantee\\
		\midrule
		Euclidean neighbourhoods jump across folds & Kernel on shortest-path distances of a $k$-NN graph (truncated Dijkstra) & Graph distances approximate geodesics (Prop.~\ref{prop:graph-geodesics}, Thm.~\ref{thm:kernel})\\
		Non-uniform sampling tilts and stretches the tensor & $\alpha=1$ normalization: divide by the degree of the target node & Density invariance (Thm.~\ref{thm:density})\\
		Curvature lifts neighbours off the tangent plane & Small bandwidth, explicit correction, optional centring & Bias $h^2B(x)$ in closed form (Thm.~\ref{thm:bias}, Rem.~\ref{rem:centred})\\
		Arbitrary scale and units & Exclude $x_i$; divide by $c_Kh^2$ & Tangent eigenvalues $\approx1$ (Thm.~\ref{thm:consistency})\\
		\botrule
	\end{tabular}
\end{table}

\begin{enumerate}
	\item \textbf{Folds.} The expectation in \eqref{eq:keyidea} is over neighbours \emph{on the
		manifold}, at small geodesic distance. A Euclidean ball may contain points of another layer, and a
	single such point adds a large displacement in a normal direction.
	\item \textbf{Density.} With samples drawn from a density $p$, the empirical average weights each
	neighbour by how many samples fall there. Where $p$ increases, the walker is pulled to the dense
	side (Figure~\ref{fig:pipeline}(c)). We will see that this tilt rotates and stretches the tensor at
	order $h^2$, the same order as the geometric information we want to keep.
	\item \textbf{Curvature.} On a curved manifold, a neighbour at geodesic offset $u$ is not at $x+u$
	but is lifted off the tangent plane, approximately by $\frac12\II_x(u,u)$, where $\II_x$ is the
	\emph{second fundamental form} (the extrinsic curvature; Appendix~\ref{app:geometry}). This produces a
	small systematic error, which we compute exactly.
\end{enumerate}

\section{The GDT algorithm, step by step}\label{sec:algorithm}

\subsection{Overview}

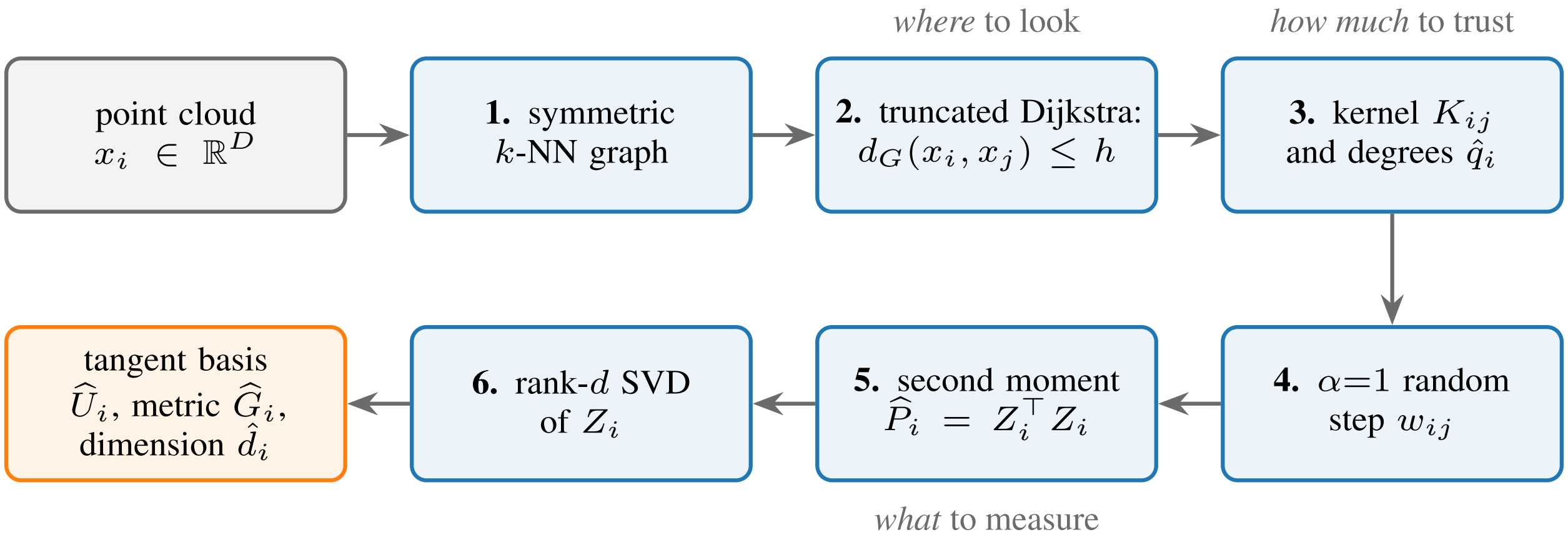
\begin{figure}[t]
	\centering
	\resizebox{\textwidth}{!}{%
	\begin{tikzpicture}[node distance=5mm and 4.5mm]
		\node[io] (in) {point cloud\\$x_i\in\R^D$};
		\node[stage,right=of in] (s1) {\textbf{1.} symmetric\\$k$-NN graph};
		\node[stage,right=of s1] (s2) {\textbf{2.} truncated Dijkstra:\\$d_G(x_i,x_j)\le h$};
		\node[stage,right=of s2] (s3) {\textbf{3.} kernel $K_{ij}$\\and degrees $\hat q_i$};
		\node[stage,below=8mm of s3] (s4) {\textbf{4.} $\alpha{=}1$ random\\step $w_{ij}$};
		\node[stage,left=of s4] (s5) {\textbf{5.} second moment\\$\Ph_i=Z_i^{\top}Z_i$};
		\node[stage,left=of s5] (s6) {\textbf{6.} rank-$d$ SVD\\of $Z_i$};
		\node[outbox,left=of s6] (o) {tangent basis $\widehat U_i$, metric $\widehat G_i$, dimension $\hat d_i$};
		\foreach \a/\b in {in/s1,s1/s2,s2/s3,s3/s4,s4/s5,s5/s6,s6/o} \draw[arr] (\a)--(\b);
		\node[font=\scriptsize,GDTgrey,above=0.5mm of s2] {\emph{where} to look};
		\node[font=\scriptsize,GDTgrey,above=0.5mm of s3] {\emph{how much} to trust};
		\node[font=\scriptsize,GDTgrey,below=0.5mm of s5] {\emph{what} to measure};
	\end{tikzpicture}}
	\caption{The stages of GDT. Stages 1--2 decide which neighbours are on the manifold, stages 3--4
		weight them, and stages 5--6 turn the weighted displacements into a tensor. Only stages 5--6 depend
		on the ambient dimension $D$.}
	\label{fig:overview}
\end{figure}

\begin{figure}[t]
	\centering
	\includegraphics[width=0.92\textwidth]{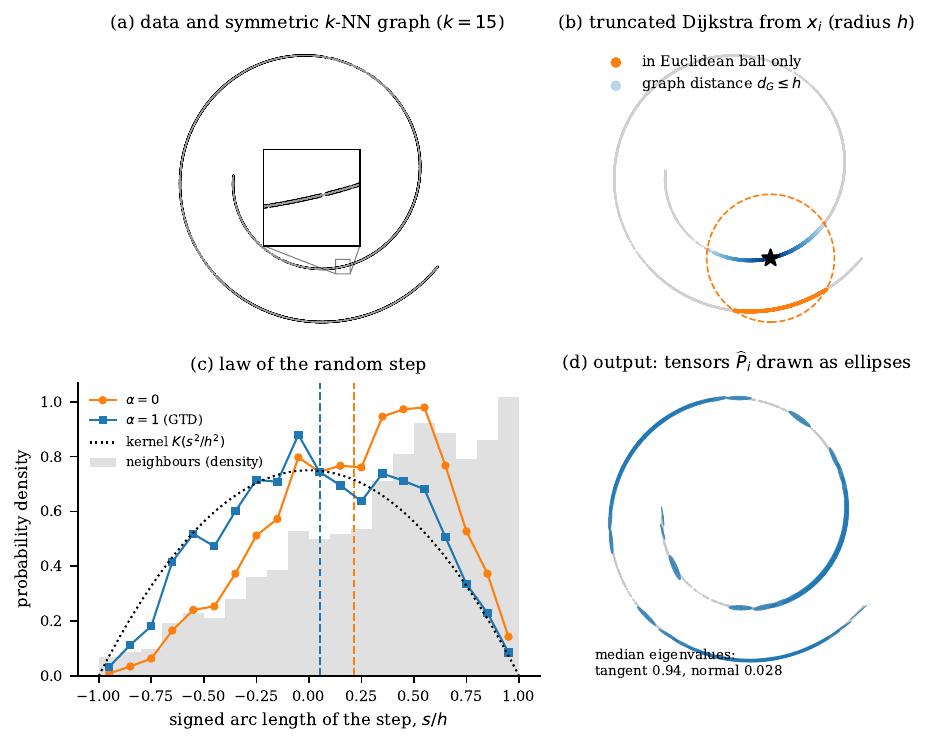}
	\caption{GDT on a folded spiral with strongly non-uniform density ($n=9000$, $k=15$, bandwidth
		$h=1.25\times$ the layer gap). (a) Data and symmetric $k$-NN graph (inset: zoom). (b) Truncated
		Dijkstra from $x_i$ (star): graph neighbours within distance $h$ follow the curve, whereas the
		Euclidean ball (dashed) also captures the next layer (orange). (c) Law of the random step as a
		function of the signed arc length: the grey bars show where the neighbours are (more on the right);
		without normalization ($\alpha=0$) the step inherits this asymmetry and its mean (dashed) moves to
		$0.22h$; with $\alpha=1$ the law follows the symmetric kernel and the mean drops to $0.05h$.
		(d) Output: tensors $\Ph_i$ drawn as ellipses; they are elongated along the curve (median tangent
		eigenvalue $0.94$, normal $0.03$).}
	\label{fig:pipeline}
\end{figure}

The input is a point cloud $\mathcal{X}_n=\{x_1,\dots,x_n\}\subset\R^D$; the output is, for every
sample, a $D\times D$ tensor $\Ph_i$ (stored in factored form), a tangent basis $\widehat U_i$, and the
local intrinsic dimension. Figure~\ref{fig:overview} shows the stages, and Figure~\ref{fig:pipeline}
runs them on a folded, non-uniformly sampled spiral.

\subsection{Step 1: the neighbourhood graph}

We build the symmetric $k$-NN graph $G_n$: $x_i$ and $x_j$ are joined when one of them is among the
$k$ nearest neighbours of the other, and the edge has length $|x_i-x_j|$. We write $r_k(x_i)$ for
the distance from $x_i$ to its $k$-th neighbour. The graph must be connected (if it is not, $k$ is
too small or the data have several components, which should be treated separately). For large $n$
or $D$, approximate nearest-neighbour search such as HNSW \cite{malkov2020efficient} makes this step
fast.

\emph{Why $k$ matters.} Each edge is a short straight chord, so for small $k$ the graph is a good
local approximation of $\M$, but too small a $k$ makes paths zig-zag. Too large a $k$ creates edges
across folds. Values $k\approx20$--$40$ worked well in all our experiments.

\subsection{Step 2: geodesic neighbourhoods by truncated Dijkstra}

Distances along $\M$ (geodesic distances) are approximated by shortest paths in $G_n$
\cite{tenenbaum2000global,bernstein2000graph}. Unlike ISOMAP, we never need all pairs: from each
$x_i$ we run Dijkstra's algorithm \cite{dijkstra1959note} and \emph{stop as soon as the frontier
	exceeds the kernel radius $h$}. The neighbourhood
\[
\mathcal{N}_i=\{j\neq i:\ d_G(x_i,x_j)\le h\}
\]
follows the data: a point on the next layer of a fold is close in $\R^D$ but its shortest path
along the graph is long, so it is never reached (Figure~\ref{fig:pipeline}(b)). The search settles
$\mathcal{O}(m)$ nodes, where $m\approx nh^d$ is the neighbourhood size, and its cost does not
depend on $D$.

How accurate are graph distances? Proposition~\ref{prop:graph-geodesics}
(Appendix~\ref{app:graph}) shows that, with high probability, all graph distances are within a
factor $1\pm\lambda_n$ of the true geodesic distances, with
$\lambda_n\lesssim(\log n/k)^{1/d}+(k/n)^{2/d}$. The two terms are the two ways a graph path can
miss a geodesic: it zig-zags because samples are not exactly on the geodesic (first term), and each
edge is a chord, slightly shorter than its arc (second term). Both vanish when $\log n\ll k\ll n$.

\subsection{Step 3: kernel weights and degrees}

With a global bandwidth $h$ we compute, for $j\in\mathcal{N}_i$,
\begin{equation}\label{eq:GDT-kernel}
	K_{ij}=K\!\left(\frac{d_G(x_i,x_j)^2}{h^2}\right),\qquad K_{ii}=0,\qquad
	\hat q_i=\sum_{j\neq i}K_{ij}.
\end{equation}
The degree $\hat q_i$ is a kernel density estimate: up to a constant, it counts how many samples lie
around $x_i$. A robust default is $h=c_h\,\mathrm{median}_ir_k(x_i)$ with $c_h\in[1,3]$, the smaller
values on strongly curved data. Setting $K_{ii}=0$ (the walker must move) does not change the
second moment, since $x_i-x_i=0$, but it removes a bias of order $1/(nh^d)$ from the normalization
and makes $\hat q_i$ a sum of independent terms, which simplifies the analysis. A spatially varying
bandwidth can be used and smoothed over the graph (Appendix~\ref{app:practical}); the experiments use
a fixed $h$.

\subsection{Step 4: the density-corrected random step}

The step probabilities are
\begin{equation}\label{eq:GDT-weights}
	w_{ij}=\frac{K_{ij}/\hat q_j}{\sum_{l\ne i}K_{il}/\hat q_l}.
\end{equation}
This is the $\alpha=1$ normalization of diffusion maps \cite{coifman2006diffusion}: each kernel
weight $K_{ij}$ is divided by the degrees of both endpoints, $K_{ij}/(\hat q_i\hat q_j)$, and the
rows are renormalized (the factor $\hat q_i$ cancels in the ratio). Why does it work? In a region
where the density increases to the right, a fixed kernel finds more neighbours on the right, and the
walker drifts in that direction. Those neighbours also have larger degrees $\hat q_j$, so dividing by
$\hat q_j$ gives each of them proportionally less weight. The two effects cancel, and the law of the
step becomes that of a uniformly sampled manifold (Figure~\ref{fig:pipeline}(c);
Theorem~\ref{thm:density}).

\subsection{Step 5: the normalized second moment}

The GDT tensor is the second moment of the step, scaled by the kernel constant:
\begin{equation}\label{eq:GDT-metric}
	\Ph_i=\frac{1}{c_Kh^2}\sum_{j\ne i}w_{ij}\,(x_j-x_i)(x_j-x_i)^{\top}
	=Z_i^{\top}Z_i,\qquad
	Z_i=\Big[\sqrt{w_{ij}/(c_K h^2)}\;(x_j-x_i)^{\top}\Big]_{j\in\mathcal{N}_i}.
\end{equation}
The $D\times D$ matrix $\Ph_i$ is never formed. The factor $Z_i$ has one row per neighbour, about $m$
rows and $D$ columns, and everything we need is in its leading singular triplets. In words, the
weights $w_{ij}$ are the transition probabilities of a geodesic, density-corrected random step from
$x_i$, and $\Ph_i$ measures how this step spreads in space. Because steps follow $\M$, $\Ph_i$ is
nearly of rank $d$ with range nearly $T_{x_i}\M$, and because of the factor $c_Kh^2$ its nonzero
eigenvalues are close to $1$, so $\Ph_i$ can be compared directly with $P_{x_i}$.

\paragraph{Centred variant.}
Replacing the second moment by the covariance of the step,
\begin{equation}\label{eq:centred}
	\Ph_i^{\,\mathrm{ctr}}=\Ph_i-\frac{\hat\mu_i\hat\mu_i^{\top}}{c_Kh^2},\qquad
	\hat\mu_i=\sum_jw_{ij}(x_j-x_i),
\end{equation}
removes the systematic drift of the walker towards the centre of curvature
(Remark~\ref{rem:centred}). We recommend the centred tensor when the goal is the tangent space and
the uncentred one when the metric (diffusion) tensor itself is needed.

\subsection{Step 6: reading the output}

Let $\hat\lambda_{i,1}\ge\hat\lambda_{i,2}\ge\dots$ be the eigenvalues of $\Ph_i$ (squared singular
values of $Z_i$) and $\widehat U_i\in\R^{D\times d}$ the top $d$ eigenvectors.
\begin{itemize}
	\item \textbf{Tangent space}: the span of $\widehat U_i$ estimates $T_{x_i}\M$.
	\item \textbf{Metric}: the best rank-$d$ approximation
	$\widehat G_i=\widehat U_i\,\mathrm{diag}(\hat\lambda_{i,1:d})\,\widehat U_i^{\top}$ estimates $P_{x_i}$.
	Its eigenvalues deviate from $1$ in a way governed by curvature (Theorem~\ref{thm:bias}).
	\item \textbf{Intrinsic dimension}: since tangent eigenvalues are close to $1$ and normal ones close
	to $0$, the number of eigenvalues above $1/2$ is an estimate of $d$ at every sample. Because $c_K$
	itself depends on $d$, the rule is applied self-consistently (Appendix~\ref{app:practical}).
	\item \textbf{Metric of an embedding}: replacing $x_j-x_i$ by $\varphi(x_j)-\varphi(x_i)$ in
	\eqref{eq:GDT-metric}, while keeping the weights computed on the data, estimates the cometric
	$d\varphi\,P\,d\varphi^{\top}$ of \eqref{eq:keyidea-push}; its inverse is the metric that undoes the
	distortion of $\varphi$ (Section~\ref{subsec:pushforward}).
\end{itemize}

\begin{algorithm}[t]
	\caption{Geodesic Diffusion Tensor (GDT)}\label{alg:GDT}
	\begin{algorithmic}[1]
		\Require point cloud $x_1,\dots,x_n\in\R^D$; neighbours $k$; bandwidth factor $c_h$; kernel $K$;
		dimension $d$ (optional); flag \emph{centred}; feature map $\varphi$ (optional, default identity).
		\Ensure tangent bases $\widehat U_i$, eigenvalues $\hat\lambda_{i,r}$ of $\Ph_i$, dimensions $\hat d_i$.
		\State Build the symmetric $k$-NN graph $G_n$; check that it is connected. \Comment{Step 1}
		\State $h\gets c_h\,\mathrm{median}_i\,r_k(x_i)$
		\For{$i=1,\dots,n$ \textbf{in parallel}} \Comment{Steps 2--3}
		\State Dijkstra from $x_i$ on $G_n$, stopped at radius $h$; \ $\mathcal{N}_i\gets\{j\ne i:d_G(x_i,x_j)\le h\}$
		\State $K_{ij}\gets K\big(d_G(x_i,x_j)^2/h^2\big)$ for $j\in\mathcal{N}_i$; \quad $\hat q_i\gets\sum_{j\in\mathcal{N}_i}K_{ij}$
		\EndFor
		\For{$i=1,\dots,n$ \textbf{in parallel}} \Comment{Steps 4--6}
		\State $w_{ij}\gets(K_{ij}/\hat q_j)\,/\sum_{l\in\mathcal{N}_i}(K_{il}/\hat q_l)$ for $j\in\mathcal{N}_i$
		\State $\delta_{ij}\gets\varphi(x_j)-\varphi(x_i)$; if \emph{centred}, $\delta_{ij}\gets\delta_{ij}-\sum_lw_{il}\delta_{il}$
		\State $Z_i\gets$ matrix with rows $\sqrt{w_{ij}}\,\delta_{ij}^{\top}/(\sqrt{c_K}\,h)$, \ so that $\Ph_i=Z_i^{\top}Z_i$
		\State $(\hat\lambda_{i,r},\widehat U_i)\gets$ leading squared singular values / right singular vectors of $Z_i$
		\EndFor
		\State If $d$ is unknown, $\hat d_i\gets\#\{r:\hat\lambda_{i,r}\ge1/2\}$ with the self-consistent rescaling of App.~\ref{app:practical}.
		\State \Return $\widehat U_i$, $\hat\lambda_{i,1:d}$ and $\hat d_i$ for all $i$
	\end{algorithmic}
\end{algorithm}

\subsection{A complete implementation in 30 lines}

Listing~\ref{lst:GDT} is a complete, runnable implementation for moderate $n$ (it stores the
truncated distances in a dense array for brevity; the public code processes rows in blocks and keeps
everything sparse). It reproduces the reference implementation to machine precision.

\begin{lstlisting}[caption={GDT in Python (NumPy, SciPy, scikit-learn).},label={lst:GDT},float=t]
import numpy as np
from scipy.sparse.csgraph import dijkstra
from sklearn.neighbors import kneighbors_graph

def GDT(X, k=30, c_h=2.0, d=2, F=None, centred=False):
    n = len(X)
    G = kneighbors_graph(X, k, mode="distance")              # step 1: k-NN graph
    h = c_h * np.median(G.max(axis=1).toarray())              # h = c_h * median r_k
    G = G.maximum(G.T)                                        # symmetric version
    Dg = dijkstra(G, directed=False, limit=h)                 # step 2: truncated Dijkstra
    K = np.clip(1 - (Dg / h) ** 2, 0, None)                   # step 3: K(t) = (1-t)_+
    np.fill_diagonal(K, 0)                                    #   the walker must move
    q = K.sum(1)                                              #   degrees q_i
    A = K / q[None, :]                                        # step 4: alpha = 1, K_ij/q_j
    Wt = A / A.sum(1, keepdims=True)                          #   random step w_ij
    Y = X if F is None else F                                 # optional feature map
    cK = 1.0 / (d + 4)                                        # c_K for K(t) = (1-t)_+
    P = np.empty((n, Y.shape[1], Y.shape[1]))
    for i in range(n):                                        # step 5: second moments
        j = np.flatnonzero(Wt[i])
        Z = (Y[j] - Y[i]) * np.sqrt(Wt[i, j])[:, None]
        if centred:
            Z = Z - np.sqrt(Wt[i, j])[:, None] * (Wt[i, j] @ (Y[j] - Y[i]))
        P[i] = Z.T @ Z / (cK * h ** 2)
    lam, U = np.linalg.eigh(P)                                # step 6: read the output
    return P, U[:, :, ::-1][:, :, :d], lam[:, ::-1]           # tensors, tangents, spectra
\end{lstlisting}

\subsection{Computational cost}

Table~\ref{tab:complexity} summarizes the cost, with $m\approx nh^d$ the typical neighbourhood size.
The geodesic stage, which distinguishes GDT from local PCA, does not depend on $D$: a truncated
Dijkstra search settles $\mathcal{O}(m)$ nodes and relaxes $\mathcal{O}(km)$ edges. The tensor stage
costs $\mathcal{O}(mDd)$ per sample with a randomized or Krylov SVD \cite{halko2011finding}, exactly
as for local PCA. Methods based on all-pairs geodesics, such as ISOMAP, need $\mathcal{O}(n^2)$
memory, and Laplacian-based metric estimators need a global eigendecomposition
\cite{perraultjoncas2013nonlinear}. GDT needs neither, and once the graph is built every sample is
processed independently, so the algorithm parallelizes trivially over CPU cores or GPU batches.

\begin{table}[t]
	\caption{Cost of Algorithm~\ref{alg:GDT} ($m\approx nh^d$ is the neighbourhood size).}\label{tab:complexity}
	\centering\footnotesize
	\begin{tabular}{@{}lll@{}}
		\toprule
		Stage & Time & Memory\\
		\midrule
		$k$-NN graph (approximate \cite{malkov2020efficient}) & $\mathcal{O}(Dn\log n)$ & $\mathcal{O}(nk)$\\
		Truncated Dijkstra and weights & $\mathcal{O}(nm(k+\log m))$ & $\mathcal{O}(m)$ per worker\\
		Local tensors (rank-$d$ SVD) & $\mathcal{O}(nmDd)$ & $\mathcal{O}(ndD)$\\
		\midrule
		Total & $\mathcal{O}(Dn\log n+nm(k+\log m+Dd))$ & $\mathcal{O}(nk+ndD)$\\
		\botrule
	\end{tabular}
\end{table}

\subsection{Choosing the parameters}

The theory of Section~\ref{sec:theory} prescribes how the parameters should scale, and gives
simple rules (Table~\ref{tab:parameters}). The main trade-off is the bandwidth: a larger $h$ averages
more neighbours (less variance) but sees more curvature (more bias). The tangent eigenvalues of
$\Ph_i$ provide a built-in diagnostic: if their median is far from $1$, either $h$ is too large for
the curvature of the data, or $k$ is too small and graph distances are inflated.

\begin{table}[t]
	\caption{Parameters of GDT and practical defaults.}\label{tab:parameters}
	\centering\footnotesize
	\begin{tabular}{@{}p{0.12\textwidth}p{0.3\textwidth}p{0.22\textwidth}p{0.26\textwidth}@{}}
		\toprule
		Parameter & Role & Default & Theory\\
		\midrule
		$k$ & resolution of the graph & $20$--$40$ & $\log n\ll k\ll n$ (graph error $\lambda_n\to0$)\\
		$h=c_h\,\mathrm{med}\,r_k$ & kernel scale & $c_h=2$; $1$--$1.5$ if strongly curved & $(k/n)^{1/d}\ll h\ll\tau$; optimal $h\propto(\log n/n)^{1/(d+4)}$\\
		$K$ & kernel profile & $(1-t)_+$ & any Lipschitz, compactly supported profile\\
		centred & covariance instead of second moment & on for tangents & removes $H_xH_x^{\top}$ term\\
		$d$ & intrinsic dimension & estimated & eigenvalue threshold $1/2$\\
		\botrule
	\end{tabular}
\end{table}

\section{Why GDT works}\label{sec:theory}

This section states the three results that justify the design of GDT and explains, with as little
machinery as possible, why they hold. All auxiliary lemmas and complete proofs are in the
appendices.

\subsection{Setting and the three sources of error}

We assume (formal statements in Appendix~\ref{app:geometry}):
\textbf{(A1)} $\M$ is a compact, smooth $d$-dimensional manifold without boundary and with positive
\emph{reach} $\tau$ (roughly, the radius of the largest ball that can roll along $\M$ without
touching it twice; $\tau$ is small when $\M$ is sharply curved or two distant parts of $\M$ come
close);
\textbf{(A2)} the samples are i.i.d., noise-free, with a smooth density $p$ bounded above and below;
\textbf{(A3)} $K$ is non-increasing, Lipschitz, supported in $[0,1]$, with $K(0)>0$;
\textbf{(A4)} the scales are ordered as
\[
\underbrace{(\log n/n)^{1/d}}_{\text{largest hole}}\;\ll\;\underbrace{(k/n)^{1/d}}_{\text{graph
		resolution}}\;\ll\;\underbrace{h}_{\text{kernel}}\;\ll\;\underbrace{\tau}_{\text{geometry}} .
\]
Each inequality makes one source of error negligible.

To analyse GDT, we compare it with the \emph{population tensor} $P_h(x)$: what GDT would return
with infinitely many samples and exact geodesic distances (Definition~\ref{def:population}). The
total error then splits into three parts, each controlled by one result:
\[
\Ph_i-P_{x_i}=
\underbrace{\Ph_i-\Ph^{*}_i}_{\text{graph distances}\ (\lambda_n)}
+\underbrace{\Ph^{*}_i-P_h(x_i)}_{\text{finite sample}\ (1/\sqrt{nh^d})}
+\underbrace{P_h(x_i)-P_{x_i}}_{\text{bias}\ (h^2)} ,
\]
where $\Ph^{*}_i$ is an ``oracle'' version of GDT that uses true geodesic distances and the true
kernel density. The first term is handled by the accuracy of graph geodesics (Appendix~\ref{app:graph}),
the second by concentration of averages, and the third by two deterministic calculations: density
invariance and the bias expansion.

\subsection{Result 1: the sampling density does not matter}

Define the \emph{volume tensor} $\bar P_h(x)$ as the population tensor of GDT for the \emph{uniform}
density on $\M$; it depends on $\M$, $K$ and $h$ but not on $p$ (equation~\eqref{eq:volume-tensor}).

\begin{theorem}[Density invariance]\label{thm:density}
	There is $h_0>0$ such that, for every density $p$ satisfying (A2) and every $0<h\le h_0$,
	\[
	\sup_{x\in\M}\|P_h(x)-\bar P_h(x)\|\le Ch^3 .
	\]
\end{theorem}

\begin{proof}[Why it holds]
	With $\alpha=1$, a neighbour $y$ of $x$ receives, in the population limit, the weight
	\[
	K\!\left(\tfrac{d_\M(x,y)^2}{h^2}\right)\frac{p(y)}{q_h(y)} ,
	\qquad q_h(y)=\int_\M K\!\left(\tfrac{d_\M(y,z)^2}{h^2}\right)p(z)\,dV(z),
	\]
	where $p(y)$ is the probability of drawing a sample at $y$ and $q_h(y)$ is the population degree.
	The degree is a kernel density estimate, so $q_h(y)\approx m_0h^dp(y)$, and the density
	\emph{cancels}: $p(y)/q_h(y)\approx1/(m_0h^d)$, the same for every neighbour, which is exactly the
	weight of the uniform density. The approximation has an error: a Taylor expansion gives
	$q_h(y)=m_0h^dp(y)\big(1+c_Kh^2\psi(y)+\mathcal{O}(h^3)\big)$, with $\psi$ a smooth function
	(Proposition~\ref{prop:density}). Inside the kernel window, $|y-x|\le h$, so
	$\psi(y)=\psi(x)+\mathcal{O}(h)$ and the weights are
	$\frac{1}{m_0h^d}\big(1-c_Kh^2\psi(x)\big)\big(1+\mathcal{O}(h^3)\big)$. The factor
	$1-c_Kh^2\psi(x)$ is the same for all neighbours and cancels when the weights are normalized.
	Only a relative perturbation $\mathcal{O}(h^3)$ is left, which changes the tensor by $\mathcal{O}(h^3)$.
	Appendix~\ref{app:density} gives the details.
\end{proof}

\paragraph{What happens without the normalization?}
With $\alpha=0$ the weights are $K\cdot p(y)$, and $p(y)=p(x)\big(1+\langle\nabla\log p(x),u\rangle+\dots\big)$
varies at \emph{first} order across the window. The walker drifts towards the dense side, and this
drift, combined with the curvature lift $\frac12\II_x(u,u)$, rotates and stretches the tensor at order
$h^2$ (Remark~\ref{rem:alpha0}), exactly the order of the geometric information. Normalization is
therefore not cosmetic: without it, two samples of the same manifold with different densities give
different tensors, and Section~\ref{subsec:exp-density} shows that the effect is large in practice.

\subsection{Result 2: the systematic error is an explicit curvature term}

Fix $x$ and an orthonormal basis $e_1,\dots,e_d$ of $T_x\M$. The \emph{mean curvature vector}
$H_x=\sum_a\II_x(e_a,e_a)$ points towards the centre of curvature; together with the second
fundamental form, it defines four small matrices: $\mathcal{A}_x$ and $\mathcal{Q}_x$ act on tangent
vectors, $\mathcal{W}_x$ on normal vectors, and $\Xi_x=\sum_ae_a(\nabla^\perp_{e_a}H)(x)^{\top}$
measures how the mean curvature \emph{varies} along $\M$ (definitions in
equation~\eqref{eq:H}). $S(x)$ is the scalar curvature.

\begin{theorem}[Bias expansion]\label{thm:bias}
	There is $h_0>0$ such that, for $0<h\le h_0$ and uniformly in $x$,
	$P_h(x)=P_x+h^2B(x)+\mathcal{O}(h^3)$, with
	\begin{equation}\label{eq:B}
		B=\underbrace{\tfrac{c_K-\rho_K}{6}SP_x-\tfrac{\rho_K}{3}(2\mathcal{A}_x+\mathcal{Q}_x)}_{\text{tangent block}}
		+\underbrace{\tfrac{\rho_K}{4}\big(H_xH_x^{\top}+2\mathcal{W}_x\big)}_{\text{normal block}}
		+\underbrace{\tfrac{\rho_K}{2}\big(\Xi_x+\Xi_x^{\top}\big)}_{\text{mixed block}}.
	\end{equation}
\end{theorem}

The formula looks heavy, but its message is simple, and it is easiest to see on the simplest curved
manifold.

\begin{proof}[Proof idea: the circle]
	Let $\M$ be a circle of radius $r$, $x$ a point on it, $T$ the unit tangent and $N$ the unit
	normal pointing to the centre. A neighbour at signed arc length $s$ sits at
	\[
	y-x=r\sin(s/r)\,T+r\big(1-\cos(s/r)\big)N=\Big(s-\frac{s^3}{6r^2}\Big)T+\frac{s^2}{2r}N+\mathcal{O}(s^4).
	\]
	By Theorem~\ref{thm:density} we may take uniform sampling, so $s$ has density proportional to
	$K(s^2/h^2)$ and, by definition of the kernel moments (with $d=1$),
	\[
	\mathbb{E}[s^2]=c_Kh^2,\qquad \mathbb{E}[s^4]=3m_4h^4/m_0=3c_K\rho_Kh^4,\qquad \mathbb{E}[s^{\mathrm{odd}}]=0 .
	\]
	Now read off the three blocks of $\frac{1}{c_Kh^2}\mathbb{E}[(y-x)(y-x)^{\top}]$:
	\begin{align*}
		\text{tangent:}&\quad \frac{\mathbb{E}\big[(s-s^3/6r^2)^2\big]}{c_Kh^2}
		=\frac{\mathbb{E}[s^2]-\mathbb{E}[s^4]/(3r^2)}{c_Kh^2}+\mathcal{O}(h^4)=1-\rho_K\frac{h^2}{r^2},\\
		\text{normal:}&\quad \frac{\mathbb{E}\big[s^4/(4r^2)\big]}{c_Kh^2}=\frac34\,\rho_K\frac{h^2}{r^2},\\
		\text{mixed:}&\quad \frac{\mathbb{E}\big[s\cdot s^2/(2r)\big]}{c_Kh^2}+\dots=0 .
	\end{align*}
	This is exactly what \eqref{eq:B} gives for a circle ($S=0$, $\mathcal{A}=\mathcal{Q}=r^{-2}TT^{\top}$,
	$H=r^{-1}N$, $\mathcal{W}=r^{-2}NN^{\top}$, $\Xi=0$). The general proof
	(Appendix~\ref{app:bias}) follows the same three moves in dimension $d$: expand the displacement
	$y-x=u+\frac12\II_x(u,u)+\frac16\gamma'''(0)+\dots$ in normal coordinates, expand the volume element,
	and integrate against the isotropic kernel, where all odd moments vanish and fourth moments produce
	the curvature contractions.
\end{proof}

\paragraph{In words.}
To leading order GDT returns the exact metric, and its first error term is an explicit curvature
tensor with three readable parts.
(i) \emph{Tangent block}: curvature slightly shortens the effective neighbourhood, so tangent
eigenvalues are a little below $1$ (for a circle, $1-h^2/(7r^2)$ with the kernel \eqref{eq:kernel}).
(ii) \emph{Normal block}: because the manifold bends, the steps have a small normal component, and a
variance of order $h^2|\II|^2$ leaks into normal directions; part of it, $H_xH_x^{\top}$, is just the
mean drift towards the centre of curvature, which centring removes (Remark~\ref{rem:centred}).
(iii) \emph{Mixed block}: the only term that can \emph{tilt} the estimated tangent space depends
on how the mean curvature varies, $\nabla^\perp H$. It vanishes on spheres, cylinders and every
manifold with parallel mean curvature, and it explains when large bandwidths hurt tangent estimation
(Corollary~\ref{cor:tangent}). Since $B$ is explicit, the bias can in principle be removed (for
example by Richardson extrapolation in $h$) or even used as a source of curvature information.

\subsection{Result 3: uniform consistency with explicit rates}

Let $\beta_n=\sqrt{\log(nD)/(nh^d)}+\lambda_n$, where $\lambda_n$ is the relative error of graph
distances (Proposition~\ref{prop:graph-geodesics}).

\begin{theorem}[Uniform consistency]\label{thm:consistency}
	Under (A1)--(A4) there are constants $C$ and $n_0$, independent of $n$, $D$ and $x$, such that for
	$n\ge n_0$, with probability at least $1-Cn^{-2}$, simultaneously for all samples,
	\[
	\|\Ph_i-P_{x_i}\|\le h^2\|B(x_i)\|+C\big(h^3+\beta_n\big),
	\qquad
	\|\widehat G_i-P_{x_i}\|\le 2\|\Ph_i-P_{x_i}\| .
	\]
	In particular, with $h\asymp(\log n/n)^{1/(d+4)}$ and $\log D\lesssim\log n$,
	\[
	\max_i\|\widehat G_i-P_{x_i}\|=\mathcal{O}_{\mathbb{P}}\Big((\log n/n)^{2/(d+4)}+\lambda_n\Big).
	\]
\end{theorem}

\begin{proof}[Why it holds]
	We bound the three error terms separately.
	
	\emph{Graph distances.} With high probability every graph distance is within a factor $1\pm\lambda_n$
	of the geodesic distance (Proposition~\ref{prop:graph-geodesics}). Since $K$ is Lipschitz, a relative
	error $\lambda_n$ in distances becomes an absolute error $\mathcal{O}(\lambda_n)$ in each kernel weight,
	and only for nearby pairs. Normalized weights inherit this error (Theorem~\ref{thm:kernel}), and so
	does the tensor, because each displacement has length at most $\approx h$ and the tensor is divided by
	$h^2$.
	
	\emph{Finite sample.} Once $x_i$ is fixed, its neighbours are independent draws from $p$ (we excluded
	$x_i$ itself), so $\Ph^{*}_i$ is a ratio of two averages over about $m=nh^d$ independent terms. An
	average of $m$ bounded terms fluctuates by about $1/\sqrt m$. For matrices, the matrix Bernstein
	inequality \cite{tropp2012user} gives the same rate at the price of a factor $D$ in the failure
	probability, i.e.\ a $\sqrt{\log D}$ in the error; a union bound over the $n$ samples adds $\log n$.
	Hence $\|\Ph^{*}_i-P_h(x_i)\|\lesssim\sqrt{\log(nD)/(nh^d)}$ for all $i$ at once.
	
	\emph{Bias.} By Theorems~\ref{thm:density} and~\ref{thm:bias},
	$\|P_h(x_i)-P_{x_i}\|\le h^2\|B(x_i)\|+Ch^3$.
	
	Adding the three bounds gives the first inequality. The second follows from the Eckart--Young
	theorem: $P_x$ has rank $d$, and the best rank-$d$ approximation of $\Ph_i$ is at least as close to
	$\Ph_i$ as $P_x$ is. Balancing the bias $h^2$ against the sampling error
	$(nh^d)^{-1/2}$ gives $h\asymp(\log n/n)^{1/(d+4)}$ and the rate. Appendix~\ref{app:concentration}
	contains the full proof.
\end{proof}

\paragraph{What this means in practice.}
(i) Random fluctuations are of the order of one over the square root of the number of neighbours, at
all samples simultaneously. (ii) The ambient dimension enters only through $\log D$: GDT remains
statistically meaningful for point clouds in thousands of dimensions, as long as the intrinsic
dimension is moderate. (iii) The bound balances geometric bias ($h^2$), statistical error
($\sqrt{\log(nD)/(nh^d)}$) and graph error ($\lambda_n$). It gives an explicit scaling for $h$ and
shows that a larger $k$ helps only until the graph error stops dominating. (iv) It also explains a
practical rule: eigenvalues of $\Ph_i$ cluster around $1$ (tangent) and $0$ (normal) up to
$\mathcal{O}(h^2+\beta_n)$, so thresholding at $1/2$ recovers $d$ whenever this error is below $1/2$.

\section{Experiments}\label{sec:experiments}

The experiments answer five practical questions. (Q1) Are the constants predicted by the theory
observed? (Q2) Does the density normalization matter? (Q3) Do geodesic neighbourhoods help on folded
manifolds, and do errors decay at the predicted rate? (Q4) How does GDT compare with standard
estimators on synthetic and real data, and where does it fail? (Q5) Can GDT measure the distortion of
an embedding?

\subsection{Protocol}\label{subsec:protocol}

GDT was implemented in Python (NumPy, SciPy \cite{virtanen2020scipy}, scikit-learn
\cite{pedregosa2011scikit}, scikit-image \cite{vanderwalt2014scikit}) with $K(t)=(1-t)_+$, a fixed
bandwidth and, unless stated otherwise, $k=30$ and $h=2\,\mathrm{median}_ir_k(x_i)$. We compare GDT
with the following ablations and baselines: \textbf{$\alpha=0$} (no density normalization);
\textbf{GDT-E} (Euclidean instead of graph distances, with the same normalization, in the spirit of
\cite{singer2012vector}); \textbf{GDT-ctr} (the centred variant); and \textbf{LPCA}, classical local
PCA on the Euclidean nearest neighbours \cite{kaslovsky2014nonasymptotic,little2017multiscale},
either with the same average neighbourhood size $\bar m$ as GDT or with $k=30$. Two further
ablations, keeping $x_i$ in its own neighbourhood and rescaling graph distances, changed tangent
errors by less than $1\%$ and are not reported. The \emph{tangent error} is
$\|\widehat U_i\widehat U_i^{\top}-P_{x_i}\|$ (the sine of the largest principal angle), and the
\emph{metric error} is $\|\Ph_i-P_{x_i}\|$. To compare with Theorem~\ref{thm:bias} we also average
the \emph{blocks} $\operatorname{tr}(P_x\Ph_i)/d$ (tangent), $\operatorname{tr}(P_x^\perp\Ph_i)/(D-d)$
(normal) and $e^{\top}\Ph_i\nu$ (mixed); being linear, these are unbiased estimates of the same
functionals of $P_h$. The synthetic manifolds, all with exact tangent spaces, are listed in
Table~\ref{tab:datasets}. Errors are averaged over interior samples for manifolds with boundary.

\begin{table}[t]
	\caption{Synthetic manifolds.}\label{tab:datasets}
	\centering\footnotesize
	\begin{tabular}{@{}lccll@{}}
		\toprule
		Manifold & $d$ & $D$ & Sampling density & Geometric feature\\
		\midrule
		Circle $S^1$ (radius 1) & 1 & 2 & uniform / $\propto1+0.9\cos\theta$ & constant curvature\\
		Sphere $S^2$ (radius 1) & 2 & 3 & uniform / $\propto e^{\kappa z}$ (vMF) & parallel mean curvature\\
		Torus $T^2$ ($R=2$, $r=1$) & 2 & 3 & uniform & $\nabla^{\perp}H\ne0$\\
		Ellipsoid (axes $1,1.5,2$) & 2 & 3 & projected Gaussian & anisotropic curvature\\
		Swiss rolls ($r=t/2$, $r=t/4$) & 2 & 3 & uniform & layer gap $\pi$ and $\pi/2$, boundary\\
		$S^3\subset\R^{10}$, $S^5\subset\R^{20}$ & 3, 5 & 10, 20 & uniform & higher intrinsic dimension\\
		Spherical cap ($\le70^\circ$) & 2 & 3 & uniform & push-forward test (Sec.~\ref{subsec:pushforward})\\
		\botrule
	\end{tabular}
\end{table}

\subsection{Q1: the theory predicts the numbers}\label{subsec:exp-bias}

\begin{figure}[t]
	\centering
	\includegraphics[width=\textwidth]{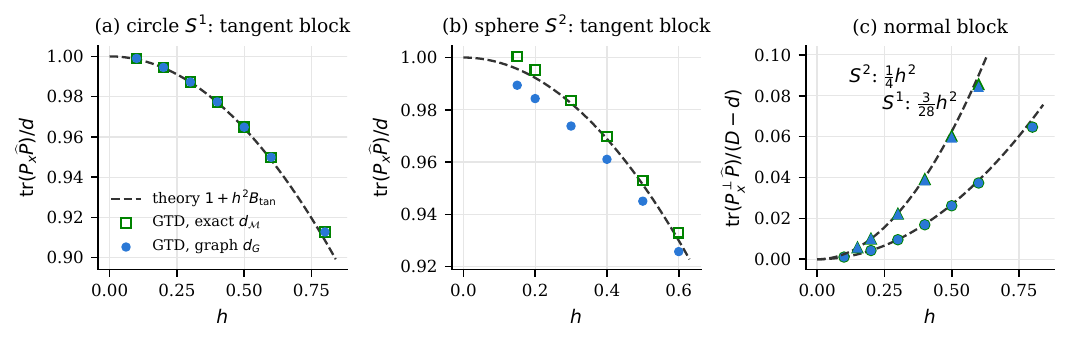}
	\caption{Q1: the bias of Theorem~\ref{thm:bias} on $S^1$ and $S^2$ ($n=20\,000$). Dashed:
		predictions $1+h^2B$. Squares: GDT with exact geodesic distances; dots: GDT with graph distances.
		(a)--(b) tangent block; (c) normal block.}
	\label{fig:bias-curves}
\end{figure}

With $c_K=1/(d+4)$ and $\rho_K=1/(d+6)$, Theorem~\ref{thm:bias} predicts the tangent and normal
blocks $1-\frac17h^2$ and $\frac3{28}h^2$ on the unit circle, and $1-\frac7{36}h^2$ and $\frac14h^2$ on
the unit sphere. Figure~\ref{fig:bias-curves} compares these predictions with GDT ($n=20\,000$),
computed with exact geodesic distances and with graph distances. With exact distances, least-squares
fits of the $h^2$ coefficients give $-0.141$ and $0.106$ on $S^1$ (theory $-0.143$, $0.107$), and
$-0.181$ and $0.245$ on $S^2$ (theory $-0.194$, $0.25$). On the sphere, the graph version is shifted
down by about $0.01$ in the tangent block only. This is the graph error $\lambda_n$: paths zig-zag
around geodesics, $d_G$ slightly overestimates $d_\M$, and kernel neighbourhoods are effectively
smaller. A separate run confirms the role of $k$: the median excess $d_G/d_\M-1$ drops from $5.9\%$
($k=8$) to $0.3\%$ ($k=30$), and the tangent block rises from $0.85$ to $0.98$. The graph error
affects the \emph{scale} of the tensor, not its orientation.

\begin{figure}[t]
	\centering
	\includegraphics[width=\textwidth]{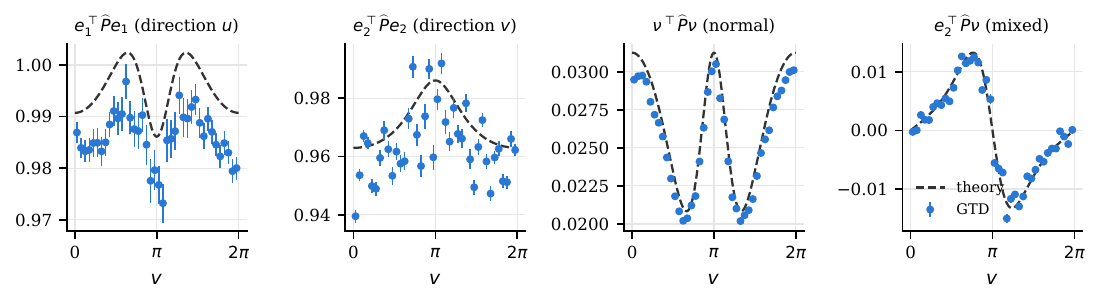}
	\caption{Q1: blocks of the GDT tensor on the torus as functions of the meridian angle $v$ (principal
		frame; bin averages $\pm2$ standard errors). Dashed: Theorem~\ref{thm:bias}.}
	\label{fig:torus}
\end{figure}

On the torus all blocks vary with the meridian angle $v$, and \eqref{eq:B} gives closed-form
predictions from the principal curvatures $\kappa_1=\cos v/(R+r\cos v)$ and $\kappa_2=1/r$. In
particular, the mixed entry is $e_2^{\top}P_h\nu=\frac{\rho_K}{2}h^2\frac{R\sin v}{r(R+r\cos v)^2}$.
Figure~\ref{fig:torus} ($n=40\,000$, $k=40$, $h=0.5$) shows that the normal and mixed blocks match the
theory, with correlations $0.997$ and $0.983$ and deviations of order $10^{-3}$ for signals of order
$10^{-2}$. This confirms the least obvious prediction of the theory: the tilt of the tangent plane is
governed by $\nabla^\perp H$ alone and vanishes at $v=0,\pi$. The tangent blocks reproduce the
predicted shape, up to the same $-0.01$ graph offset.

\subsection{Q2: density normalization is essential}\label{subsec:exp-density}

\begin{figure}[t]
	\centering
	\includegraphics[width=\textwidth]{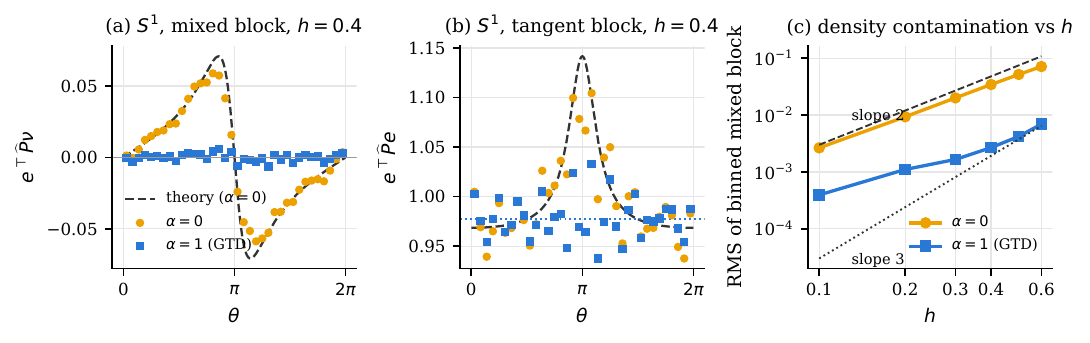}
	\caption{Q2: density invariance on $S^1$ with $p\propto1+0.9\cos\theta$ ($n=20\,000$). (a) mixed and
		(b) tangent blocks at $h=0.4$; dashed: Remark~\ref{rem:alpha0} for $\alpha=0$; dotted in (b):
		uniform-density value. (c) contamination of the mixed block versus $h$.}
	\label{fig:density}
\end{figure}

\begin{figure}[t]
	\centering
	\includegraphics[width=0.7\textwidth]{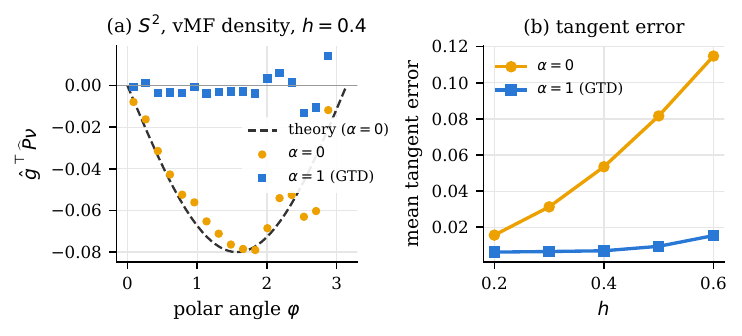}
	\caption{Q2: the same effect on $S^2$ with a von Mises--Fisher density. (a) Mixed block along the
		polar angle at $h=0.4$ (dashed: prediction for $\alpha=0$). (b) Mean tangent error versus $h$.}
	\label{fig:density-sphere}
\end{figure}

We sample the circle with density $p\propto1+0.9\cos\theta$, so that the densest region has $19$
times more points than the sparsest. For $\alpha=0$, Remark~\ref{rem:alpha0} predicts a mixed block
$\frac{3\rho_K}{2}h^2\,\frac{0.9\sin\theta}{1+0.9\cos\theta}$ and a tangent block
$1+h^2(-\frac17+\frac4{35}\frac{p''}{p})$; for $\alpha=1$, Theorem~\ref{thm:density} predicts the
uniform-density values. Figure~\ref{fig:density} confirms both predictions. The $\alpha=0$ mixed block
follows the theoretical curve (correlation $0.99$) and grows with slope $1.85$ in $h$ (theory: $2$),
while with $\alpha=1$ it is ten times smaller at $h=0.6$. On the sphere with a von Mises--Fisher
density $p\propto e^{2z}$ (Figure~\ref{fig:density-sphere}), the $\alpha=0$ estimator tilts towards the
density gradient with $0.96$ times the predicted amplitude. Its mean tangent error grows from $0.016$
to $0.115$ as $h$ goes from $0.2$ to $0.6$, while that of GDT stays between $0.006$ and $0.015$.

\subsection{Q3: folds and convergence}\label{subsec:exp-folds}

\begin{figure}[t]
	\centering
	\includegraphics[width=\textwidth]{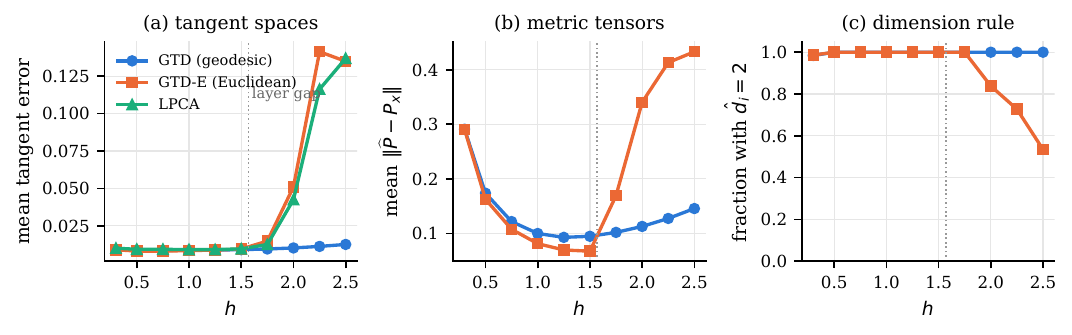}
	\caption{Q3: tight Swiss roll (dotted line: layer gap). (a) tangent error, (b) metric error and (c)
		fraction of samples with $\hat d_i=2$, versus $h$.}
	\label{fig:swiss}
\end{figure}

\begin{figure}[t]
	\centering
	\includegraphics[width=0.8\textwidth]{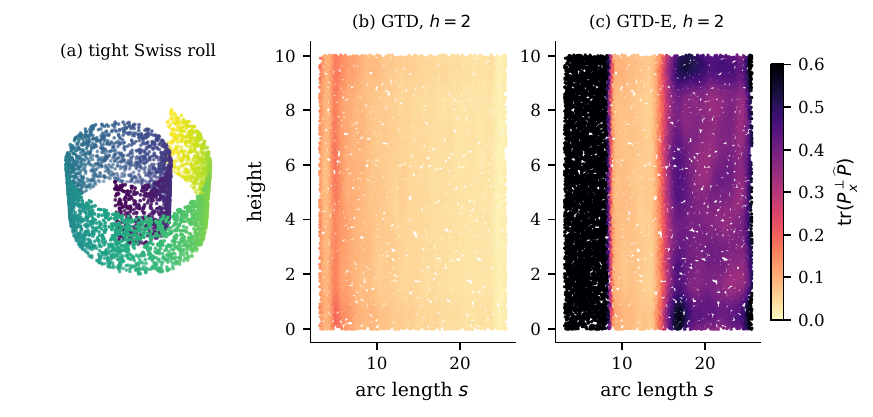}
	\caption{Q3: (a) the tight Swiss roll; (b)--(c) normal energy $\operatorname{tr}(P^\perp_x\Ph_i)$ in
		the intrinsic coordinates (arc length, height) at $h=2$, for GDT and for its Euclidean ablation. Dark
		regions of GDT-E are samples whose Euclidean neighbourhood crosses to another layer.}
	\label{fig:swiss-maps}
\end{figure}

\paragraph{Folds.}
On the tight Swiss roll, whose layers are $\pi/2\approx1.57$ apart ($n=20\,000$, $k=20$), we increase
$h$ from $0.3$ to $2.5$ (Figures~\ref{fig:swiss} and~\ref{fig:swiss-maps}). Below the layer gap all
estimators agree, and GDT-E even has a slightly smaller metric error, since it does not suffer from
graph distortion. Beyond the gap, Euclidean neighbourhoods include the adjacent layer. The metric
error of GDT-E jumps from $0.07$ to $0.43$, its tangent error grows more than tenfold, and the dimension
rule fails at $47\%$ of the samples. LPCA degrades in the same way. GDT is insensitive to the gap:
its tangent error stays between $0.008$ and $0.013$, and its metric error grows smoothly, as the bias
term $h^2B$ predicts. The maps of the normal energy $\operatorname{tr}(P^\perp_x\Ph_i)$ in
Figure~\ref{fig:swiss-maps} show the same contrast sample by sample: at $h=2$ the normal energy of GDT
stays uniformly small, whereas that of GDT-E is large over most of the roll, where Euclidean
neighbourhoods reach another layer.

\begin{figure}[t]
	\centering
	\includegraphics[width=\textwidth]{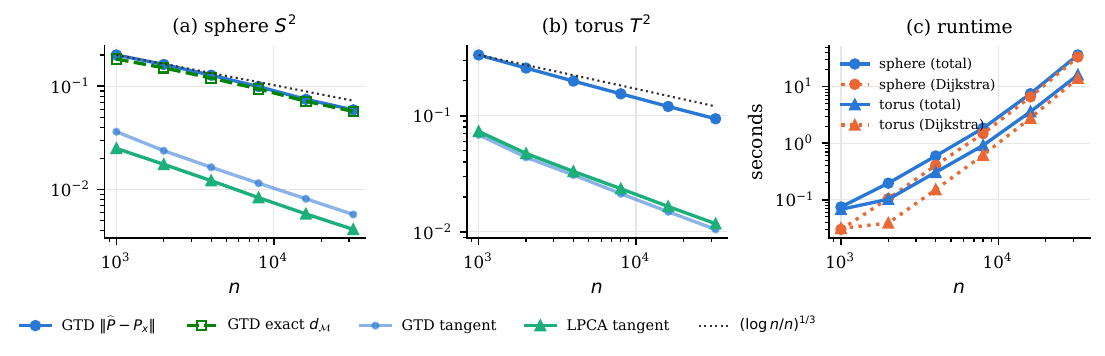}
	\caption{Q3: convergence as $n$ grows (3 replicates). (a)--(b) metric error of GDT (with graph and,
		for the sphere, exact distances) and tangent errors of GDT and LPCA; dotted: $(\log n/n)^{1/3}$.
		(c) wall-clock time.}
	\label{fig:convergence}
\end{figure}

\paragraph{Convergence rates.}
Theorem~\ref{thm:consistency} predicts a metric error of order $(\log n/n)^{1/3}$ for $d=2$. We sampled
the sphere and the torus with $n$ from $1000$ to $32\,000$, with $h\propto(\log n/n)^{1/6}$ and
$k=\lceil2n^{1/3}\rceil$, so that $\lambda_n\to0$ (Figure~\ref{fig:convergence}). The fitted log--log
slopes of the metric error are $-0.36$ (sphere) and $-0.37$ (torus). With exact distances the error is
only $3$--$9\%$ smaller, so graph distortion does not limit the rate in this regime. Tangent errors
decay faster (slopes about $-0.53$), since their bias involves $\nabla^\perp H$ only. On the sphere this
bias vanishes, and LPCA, which weights all neighbours equally and thus has a larger effective sample
size, is about $30\%$ more accurate. On the torus, GDT is more accurate at every $n$. Run time grows
almost linearly in $n$ (Figure~\ref{fig:convergence}(c)).

\subsection{Q4: comparison with local estimators}\label{subsec:exp-benchmark}

Table~\ref{tab:tangent} compares tangent errors on all manifolds ($n=5000$, five replicates). Four
observations stand out.
(i) Removing the density normalization always hurts: the $\alpha=0$ errors are $23$--$55\%$ larger for
$d\le3$.
(ii) When folds are far apart, graph and Euclidean kernels give similar tangent spaces, except for
$d\ge3$, where graph distortion grows like $(\log n/k)^{1/d}$.
(iii) The centred variant is the best estimator at matched neighbourhood size on seven of eight
manifolds. It improves on LPCA by $20$--$36\%$ for $d\le2$ ($4\%$ on the non-uniform sphere) and by
$17\%$ on $S^3$. Its gain over uncentred GDT grows with $|H|$, as the theory predicts: a factor $1.7$
on $S^2$, $3.2$ on $S^3$ and $9.4$ on $S^5$, where the uncentred tensor fails because its normal
eigenvalue reaches the level of the tangent ones.
(iv) LPCA with $k=30$, which uses about four times fewer neighbours, wins on the ellipsoid and the
non-uniform sphere, so $c_h=2$ is larger than optimal there.

A bandwidth sweep ($c_h=1.5,2,3$) shows that, at matched neighbourhood size, the advantage of GDT over
LPCA on manifolds with $\nabla^\perp H\ne0$ \emph{grows} with $h$. On the ellipsoid the two are tied at
$c_h=1.5$, but GDT is $29\%$ more accurate at $c_h=3$. This agrees with Corollary~\ref{cor:tangent}: the
GDT kernel down-weights the farthest, most curved neighbours, which the hard $k$-NN cut-off of LPCA
weights fully. The metric error, in contrast, is dominated by the deviation of the tangent eigenvalues
from one. There the uniform scale reduction caused by $\lambda_n$ costs GDT $4$--$11\%$ for $d=2$ and
more for $d\ge3$, and GDT-E has the smallest metric error on most manifolds without nearby folds.

\begin{table}[t]
	\caption{Mean tangent error ($\times10^2$), 5 replicates of $n=5000$ ($10\,000$ for $S^5$), $k=30$,
		$h=2\,\mathrm{median}_ir_k$. Standard deviations are at most $0.11$ for $d\le2$, $0.30$ for $S^3$ and
		$0.67$ for $S^5$. Bold: best at matched neighbourhood size (all columns but LPCA$_{30}$).}\label{tab:tangent}
	\centering\footnotesize\setlength{\tabcolsep}{4pt}
	\begin{tabular}{@{}lcccccccc@{}}
		\toprule
		Manifold & $d$ & $\bar m$ & GDT & GDT-ctr & $\alpha=0$ & GDT-E & LPCA$_{\bar m}$ & LPCA$_{30}$\\
		\midrule
		Circle & 1 & 59 & 0.11 & \textbf{0.09} & 0.16 & 0.11 & 0.13 & 0.10\\
		Sphere $S^2$ & 2 & 116 & 1.43 & \textbf{0.85} & 1.98 & 1.41 & 1.06 & 1.16\\
		Sphere $S^2$ (vMF) & 2 & 117 & 1.84 & \textbf{1.61} & 2.57 & 1.84 & 1.67 & 1.02\\
		Torus $T^2$ & 2 & 116 & 3.06 & \textbf{2.47} & 3.76 & 3.08 & 3.32 & 2.91\\
		Ellipsoid & 2 & 116 & 2.25 & \textbf{1.72} & 3.49 & 2.33 & 2.68 & 1.59\\
		Swiss roll & 2 & 109 & 1.19 & \textbf{0.96} & 1.51 & 1.16 & 1.30 & 1.38\\
		$S^3\subset\R^{10}$ & 3 & 186 & 5.11 & \textbf{1.60} & 6.45 & 4.06 & 1.92 & 2.82\\
		$S^5\subset\R^{20}$ & 5 & 308 & 28.41 & 3.03 & 30.08 & 20.37 & \textbf{2.57} & 5.60\\
		\botrule
	\end{tabular}
\end{table}

\paragraph{Intrinsic dimension.}
The self-consistent rule returns the correct dimension on every replicate for $d\le3$, at
$96$--$100\%$ of the individual samples, including the Swiss roll and the non-uniform sphere. The
eigengap criteria of GDT and of LPCA overestimate the dimension of $S^3$ and $S^5$, while the
maximum-likelihood estimator of \cite{levina2004maximum} is accurate on average. On $S^5$ with
$n=10\,000$ the rule fails: with about $300$ neighbours in five dimensions, the tangent eigenvalues
spread between $0.48$ and $0.78$, and the smallest falls below $1/2$. The rule is consistent, but in
high intrinsic dimension it needs large samples.

\begin{figure}[t]
	\centering
	\includegraphics[width=\textwidth]{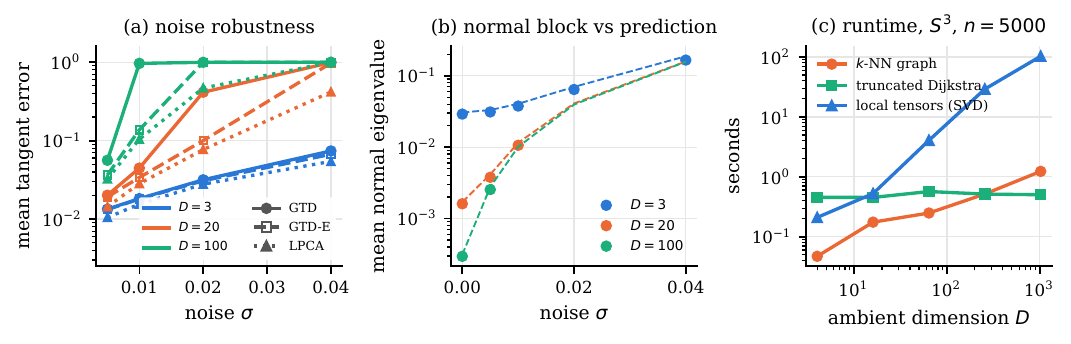}
	\caption{Q4: (a) tangent error on $S^2\subset\R^D$ with Gaussian noise ($n=8000$, $h=0.35$). (b) Normal
		eigenvalue of GDT and the prediction $h^2/(4(D-d))+2\sigma^2/(c_Kh^2)$ (dashed). (c) Run time of the
		three stages for $S^3\subset\R^D$ ($n=5000$).}
	\label{fig:noise}
\end{figure}

\paragraph{Noise, ambient dimension and cost.}
We embedded $S^2$ ($n=8000$) isometrically in $\R^D$ and added Gaussian noise of standard deviation
$\sigma$ in all coordinates (Figure~\ref{fig:noise}). For $D=3$ all methods degrade gracefully, and the
normal eigenvalue of GDT follows $\frac{h^2}{4(D-d)}+\frac{2\sigma^2}{c_Kh^2}$ within $12\%$ (the
factor $2$ comes from the noise at both endpoints of each displacement). For larger $D$, GDT breaks
down first. At $D=20$ and $\sigma=0.02$ its tangent error reaches $0.41$, against $0.10$ for GDT-E and
$0.08$ for LPCA. The reason is instructive: every graph edge is inflated by about $\sqrt{2D}\,\sigma$,
shortest paths accumulate the noise of all their edges, graph distances become too large, and kernel
neighbourhoods shrink (from $238$ to $36$ points at $D=100$, $\sigma=0.02$). Graph geodesics are thus
the most noise-sensitive component of GDT. Without noise, the estimates do not depend on $D$, the
Dijkstra stage takes $0.45$--$0.57$\,s for $D$ from $4$ to $1024$ ($S^3$, $n=5000$), and the SVD stage
grows roughly linearly in $D$, as predicted by Table~\ref{tab:complexity}.

\subsection{Q4 on real data: image manifolds and handwritten digits}\label{subsec:exp-real}

\begin{figure}[t]
	\centering
	\includegraphics[width=0.62\textwidth]{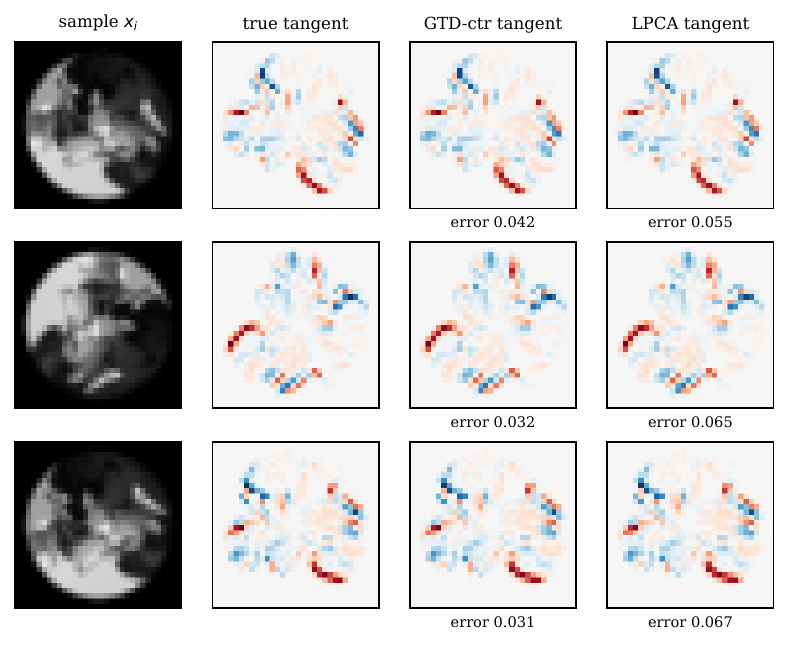}
	\caption{Rotation manifold of a natural image ($D=1024$): a sample, the true tangent
		$\partial x/\partial\theta$, and the unit tangents estimated by centred GDT and by local PCA
		($c_h=1$), shown as images with their errors.}
	\label{fig:image-tangents}
\end{figure}

\begin{figure}[t]
	\centering
	\includegraphics[width=\textwidth]{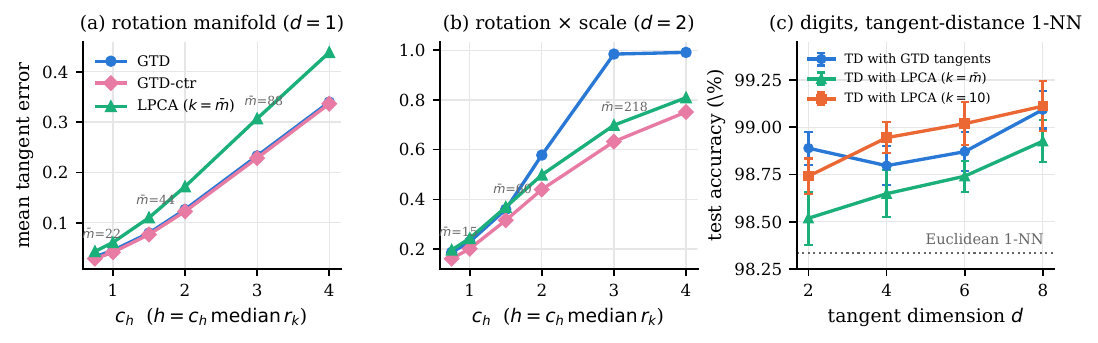}
	\caption{Real data. (a)--(b) Tangent error on the image manifolds versus the bandwidth factor $c_h$
		(matched neighbourhood size). (c) Accuracy of tangent-distance 1-NN on the handwritten digits (10
		random 70/30 splits, standard errors).}
	\label{fig:real}
\end{figure}

\paragraph{Image manifolds.}
To obtain real high-dimensional data with a \emph{known} tangent space, we rotated (and, in a second
dataset, rescaled by $s\in[0.75,1.25]$) a smoothed $128\times128$ crop of the standard
\texttt{camera} photograph of scikit-image, downsampled it to $32\times32$ and applied a smooth disk
mask. The result is a closed curve ($d=1$) and a cylinder ($d=2$) in $\R^{1024}$, with tangents
obtained by finite differences. Such image manifolds are strongly curved: a small rotation changes many
pixels. We used $n=2500$ rotations (uniform or with density $\propto1+0.8\cos\theta$) and $n=5000$
rotation--scale pairs, with $k=30$ and $c_h=1$ (Table~\ref{tab:real}). The centred GDT reduces the
error of LPCA by $33\%$ under uniform sampling and by $56\%$ under non-uniform sampling, where the
$\alpha=0$ ablation loses $16$--$19\%$. On the harder rotation--scale manifold, it is again the best
estimator ($18\%$ below LPCA). Figure~\ref{fig:real}(a)--(b) shows that the centred variant beats LPCA
at every bandwidth. The uncentred tensor, in contrast, breaks down on the rotation--scale manifold for
$c_h\ge2$, because of the $H_xH_x^\top$ term. The dimension rule is correct at $99$--$100\%$ of the
samples. Figure~\ref{fig:image-tangents} displays estimated tangent vectors as images: both estimates
reproduce the moving edges of the true tangent, and the GDT estimate is the closer one in every example
shown.

\begin{table}[t]
	\caption{Tangent errors ($\times10^2$) on image manifolds ($D=1024$; 3 replicates, 2 for rotation
		$\times$ scale; standard deviations $\le0.17$). $\hat d$: dimension rule, with the percentage of
		samples at which it is exact.}\label{tab:real}
	\centering\footnotesize\setlength{\tabcolsep}{4pt}
	\begin{tabular}{@{}lcccccccc@{}}
		\toprule
		Image manifold & $d$ & GDT & GDT-ctr & $\alpha=0$ & GDT-E & LPCA$_{\bar m}$ & LPCA$_{30}$ & $\hat d$ (\%)\\
		\midrule
		Rotation, uniform & 1 & 4.60 & \textbf{4.24} & 5.34 & 4.60 & 6.28 & 6.37 & 1 (100)\\
		Rotation, non-uniform & 1 & 3.02 & \textbf{2.95} & 3.58 & 3.02 & 6.66 & 7.39 & 1 (99.4)\\
		Rotation $\times$ scale & 2 & 22.86 & \textbf{20.03} & 25.42 & 22.97 & 24.31 & 25.14 & 2 (98.8)\\
		\botrule
	\end{tabular}
\end{table}

\paragraph{Handwritten digits.}
On the $8\times8$ digits of scikit-learn ($1797$ images in $\R^{64}$) we used tangent-distance
nearest-neighbour classification \cite{simard1998transformation}. Tangent bases $\widehat U_i$ are
estimated within each class ($k=10$, $c_h=3$), and a test image $q$ receives the label of the training
image minimizing $\|(I-\widehat U_i\widehat U_i^{\top})(q-x_i)\|$, i.e.\ the distance from $q$ to the
local tangent plane at $x_i$ rather than to $x_i$ itself. With GDT tangents, the error rate falls from
$1.67\%$ (Euclidean 1-NN) to $1.11\%$ with $d=2$ and to $0.91\%$ with $d=8$
(Figure~\ref{fig:real}(c)). At matched neighbourhood size, GDT tangents beat LPCA tangents for every
$d$ (by $0.13$ to $0.37$ points, $p\approx0.01$ at $d=2$), and they are comparable to LPCA with
$k=10$. With about $125$ images per class and an intrinsic dimension of $6$--$10$, the dimension rule
returns no positive dimension. This is the same sampling limitation as on $S^5$.

\subsection{Q5: measuring the distortion of an embedding}\label{subsec:pushforward}

As explained in Section~\ref{subsec:keyidea}, GDT can measure how a map $\varphi$ distorts the data:
keep the weights computed on the point cloud and replace the displacements by
$\varphi(x_j)-\varphi(x_i)$. The result estimates the cometric $d\varphi\,P\,d\varphi^{\top}$, and its
inverse $\widehat G_i$ is the local ruler that undoes the distortion
(Proposition~\ref{prop:pushforward}). We test this on two cases with exact answers.

\paragraph{A linear chart.}
We sampled $n=20\,000$ points uniformly on the flat square $[-1,1]^2\subset\R^3$ and used the
coordinates $\varphi=Ax$ with $A=\begin{pmatrix}2&0.5\\0&0.7\end{pmatrix}$, so that the exact cometric
is $AA^{\top}$ with entries $(4.25,\,0.35,\,0.49)$. A flat manifold has no curvature bias ($B=0$),
so the only errors are sampling and graph distortion. Averaging over interior samples (three seeds,
$k=30$, $c_h=2$), GDT gives $(4.18,\,0.344,\,0.483)$, a uniform contraction of about $1.5\%$ caused by
graph distances, exactly as in Section~\ref{subsec:exp-bias}; with exact distances it gives
$(4.26,\,0.350,\,0.492)$. Seed-to-seed standard deviations are at most $0.006$.

\begin{figure}[t]
	\centering
	\includegraphics[width=\textwidth]{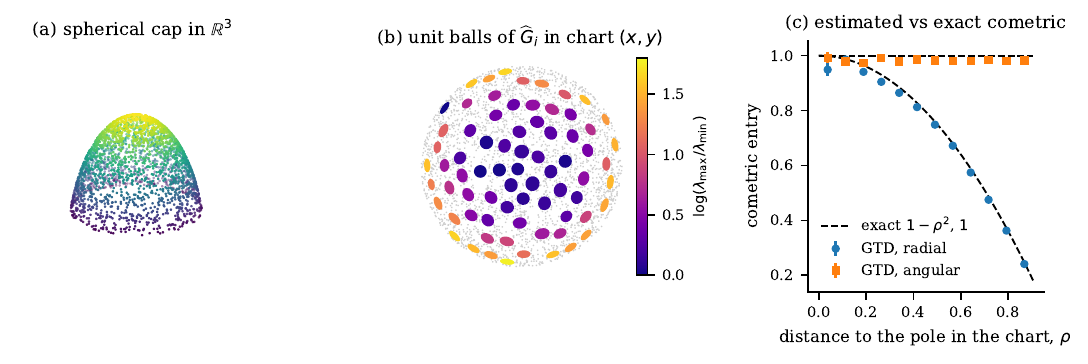}
	\caption{Q5: measuring the distortion of a chart. (a) Spherical cap ($n=20\,000$). (b) Orthographic
		coordinates with the unit balls of the estimated metric $\widehat G_i$, coloured by anisotropy. (c)
		Radial and angular entries of the estimated cometric versus the distance to the pole (bin averages
		$\pm2$ standard errors) and their exact values $1-\rho^2$ and $1$ (dashed).}
	\label{fig:pushforward}
\end{figure}

\paragraph{A curved chart.}
We sampled $n=20\,000$ points uniformly on the spherical cap of polar angle at most $70^\circ$ and used
the orthographic chart $\varphi(x,y,z)=(x,y)$. A short calculation shows that the exact cometric is
$I-\varphi\varphi^{\top}$: its radial eigenvalue is $1-\rho^2$ ($\rho=|\varphi|$) and its angular
eigenvalue is $1$, so the chart compresses the cap radially near its rim
(Figure~\ref{fig:pushforward}). With $k=30$ and $c_h=2$ ($h\approx0.089$, about $117$ neighbours per
sample), the bin-averaged radial and angular entries of the GDT cometric follow the exact curves
within $0.03$--$0.06$ over the whole cap, and the median relative error of individual tensors is
$9$--$10\%$, which is the $1/\sqrt{m}\approx0.09$ sampling error predicted by
Theorem~\ref{thm:consistency}. The unit balls of $\widehat G_i$ are circles near the pole and become
flattened radially towards the rim, which is how the metric compensates for the compression of the
chart.

\subsection{How local metrics reshape a $k$-NN graph}\label{subsec:exp-graph}

Many learning algorithms consume a $k$-NN graph rather than the data themselves. We therefore asked
how the GDT tensors change such a graph: which edges they lengthen, and whether this changes the
structure seen by graph-based methods. We study a synthetic control and five real datasets, chosen to
contrast two situations: classes that are distinct manifolds meeting across a gap, and classes that
touch along common tangent directions.

\paragraph{Protocol.}
For each dataset we build the symmetric $k$-NN graph with $k=15$. If it is disconnected, $k$ is
increased until it is connected, except when the data consist of genuinely separate manifolds (COIL-20
below), where the components are joined by the shortest edges between them, as in ISOMAP
implementations \cite{tenenbaum2000global}. GDT is run on the same graph with the defaults of
Section~\ref{sec:algorithm} ($c_h=2$, $K(t)=(1-t)_+$, uncentred tensor, $c_K$ computed with the
maximum-likelihood dimension estimate $\hat d$ \cite{levina2004maximum}). Each edge then receives the
Riemannian length of the trapezoidal rule,
\begin{equation}\label{eq:edge-length}
	L^{\mathrm{GDT}}_{ij}=\tfrac12\Big(\sqrt{\delta_{ij}^{\top}M_i\,\delta_{ij}}+\sqrt{\delta_{ij}^{\top}M_j\,\delta_{ij}}\Big),
	\qquad \delta_{ij}=x_j-x_i,\qquad M_i=(\Ph_i+\varepsilon I)^{-1},
\end{equation}
which is compared with the Euclidean length $L^{\mathrm{E}}_{ij}=|\delta_{ij}|$. Because the tangent
eigenvalues of $\Ph_i$ are of order one, a displacement along the estimated tangent space keeps
approximately its Euclidean length, whereas a displacement normal to it is stretched by up to
$1/\sqrt{\varepsilon}$. We fixed $\varepsilon=0.1$ in advance (limit stretch $3.16$). Since
$\Ph_i=Z_i^{\top}Z_i$ has rank at most the neighbourhood size, $M_i$ is applied through the singular value
decomposition $Z_i=U_i\Sigma_iV_i^{\top}$,
\[
\delta^{\top}M_i\delta=\sum_r\frac{(v_{i,r}^{\top}\delta)^2}{\sigma_{i,r}^2+\varepsilon}
+\frac{|\delta|^2-\sum_r(v_{i,r}^{\top}\delta)^2}{\varepsilon},
\]
so that no $D\times D$ matrix is formed even for $D=1024$. Both graphs use the similarity
$w_{ij}=\exp(-L_{ij}^2/\sigma^2)$, with $\sigma$ the median edge length of each graph.

We measure the effect at two levels. At the \emph{edge level}, the AUC of the edge length as a detector
of inter-class edges tells whether long edges are the ones that join different classes. Because GDT
also rescales edges according to the local sampling scale, we additionally report a
\emph{length-stratified AUC}: edges are split into quintiles of their Euclidean length, the AUC is
computed within each quintile (quintiles with fewer than five edges of either type are skipped) and
averaged with weights proportional to the number of inter-class edges. Within a stratum the Euclidean
length carries almost no information, so this AUC isolates what GDT adds through the \emph{direction} of
the edge. At the \emph{graph level}, we report the share of the total edge weight carried by inter-class
edges, the adjusted Rand index (ARI) of spectral clustering of the weighted graph, and the 5-fold $5$-NN
accuracy of a two-dimensional force-directed (Fruchterman--Reingold) layout, in which edges act as
springs of stiffness $w_{ij}$; layout statistics are averaged over three to five random
initializations.

\begin{table}[t]
	\caption{Euclidean (E) versus GDT-weighted (G) $k$-NN graphs ($\varepsilon=0.1$). $\hat d$:
		maximum-likelihood intrinsic dimension; $m$: mean GDT neighbourhood size; inter: fraction of inter-class
		edges. AUC: area under the ROC curve of the edge length as a detector of inter-class edges, over all
		edges and stratified by Euclidean length (see text). Weight: share of the edge weight on inter-class
		edges (lower is better). ARI: spectral clustering of the weighted graph. Acc.: $5$-NN accuracy of the
		spring layout (standard deviations over initializations $\le0.8$ points). Improvements larger than this variability are in bold. $^{\dagger}$COIL-20 uses $c_h=1.5$ and joins its three
		components by their two shortest edges (see text); all other datasets use $c_h=2$.}\label{tab:graph-summary}
	\centering\footnotesize\setlength{\tabcolsep}{3pt}
	\begin{tabular}{@{}lrrrrrrcccccc@{}}
		\toprule
		& & & & & & & \multicolumn{2}{c}{Edge level} & \multicolumn{3}{c}{Graph level}\\
		\cmidrule(lr){8-9}\cmidrule(lr){10-12}
		Dataset & $n$ & $D$ & $k$ & $\hat d$ & $m$ & inter & AUC & Stratified AUC & Weight (\%) & ARI & Acc.\ (\%)\\
		& & & & & & (\%) & E $\to$ G & E $\to$ G & E $\to$ G & E $\to$ G & E $\to$ G\\
		\midrule
		\multicolumn{12}{@{}l}{\emph{Classes are distinct manifolds}}\\
		Two Swiss rolls & 2000 & 3 & 15 & 2 & 59 & 14.5 & \textbf{.945 $\to$ .976} & \textbf{.51 $\to$ .78} & \textbf{3.3 $\to$ 1.4} & .000 $\to$ .000 & \textbf{86.5 $\to$ 93.6}\\
		COIL-20$^{\dagger}$ & 1440 & 1024 & 15 & 3 & 33 & 16.8 & \textbf{.832 $\to$ .880} & \textbf{.60 $\to$ .74} & \textbf{5.7 $\to$ 5.6} & \textbf{.742 $\to$ .770} & \textbf{86.5 $\to$ 88.9}\\
		\midrule
		\multicolumn{12}{@{}l}{\emph{Classes touch along common tangent directions}}\\
		Digits & 1797 & 64 & 15 & 7 & 81 & 6.2 & \textbf{.871 $\to$ .892} & \textbf{.64 $\to$ .76} & 3.4 $\to$ 4.1 & .735 $\to$ .733 & 92.8 $\to$ 92.1\\
		MNIST & 3000 & 784 & 15 & 12 & 142 & 22.9 & \textbf{.659 $\to$ .724} & \textbf{.54 $\to$ .69} & 18.7 $\to$ 19.5 & .477 $\to$ .475 & \textbf{57.9 $\to$ 59.3}\\
		Wine & 178 & 13 & 15 & 6 & 57 & 10.9 & .789 $\to$ .776 & \textbf{.59 $\to$ .61} & 6.4 $\to$ 8.0 & .865 $\to$ .833 & 96.8 $\to$ 95.9\\
		Iris & 149 & 4 & 25 & 3 & 53 & 10.0 & .632 $\to$ .610 & .49 $\to$ .48 & 7.2 $\to$ 8.1 & .834 $\to$ .834 & 96.1 $\to$ 96.4\\
		\botrule
	\end{tabular}
\end{table}

\paragraph{Datasets.}
The synthetic control consists of two interleaved Swiss rolls in $\R^3$ (radii $t$ and $t+\pi$ for
$t\in[2\pi,5\pi]$, height $20$, $1000$ points each, sampling density proportional to
$1+0.8\sin(1.5\,t)$), so that layers of the two rolls alternate at a radial distance $\pi$, comparable to
the median $k$-th neighbour distance ($2.9$). COIL-20 contains $72$ views of each of $20$ objects rotated
on a turntable \cite{nene1996coil}; each object traces a closed curve in image space, and we use the
$32\times32$ version ($D=1024$). We also include the scikit-learn digits ($8\times8$ images), a
stratified sample of $3000$ MNIST training images (pixels in $[0,1]$), the wine data (standardized
features) and the iris data (features in centimetres, one duplicate removed). All results are summarized
in Table~\ref{tab:graph-summary}.

\begin{figure}[t]
	\centering
	\includegraphics[width=\textwidth]{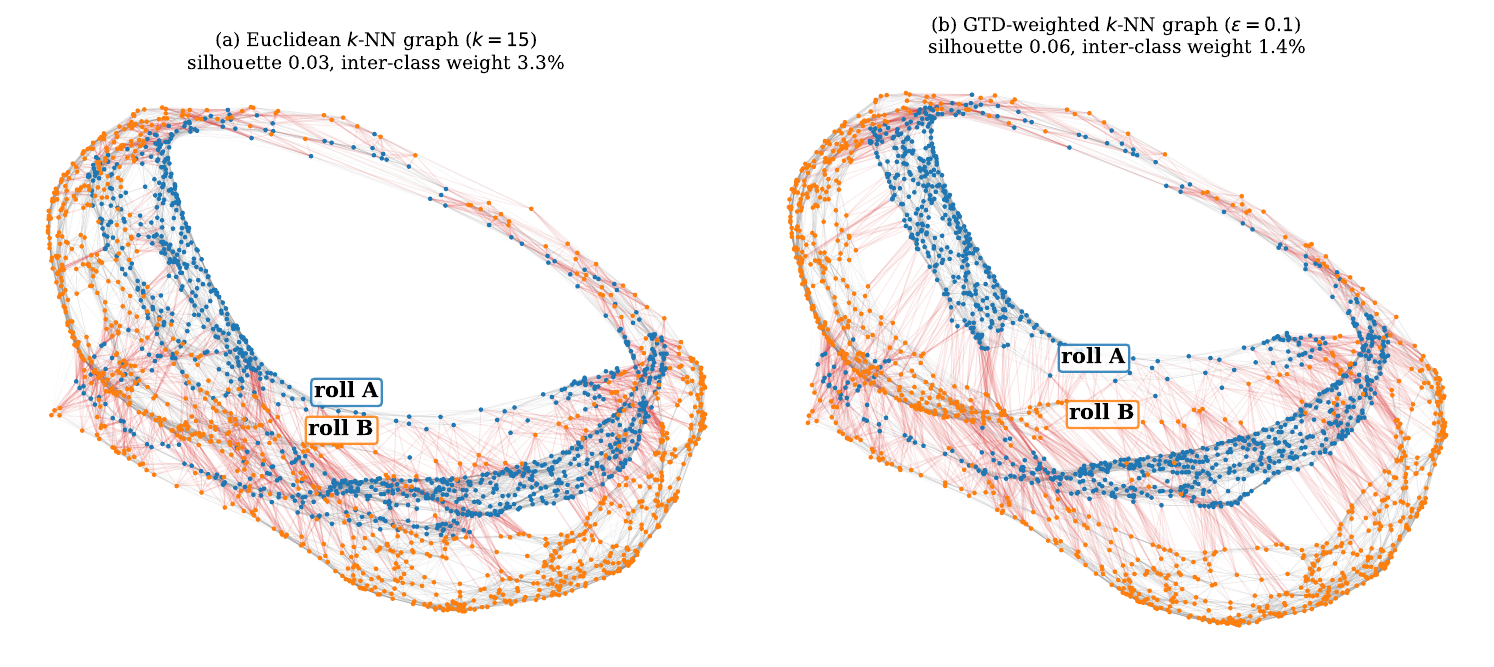}
	\caption{Spring layouts of the $k$-NN graph of two interleaved Swiss rolls ($n=2000$, $k=15$); grey edges
		join points of the same roll and red edges points of different rolls, with opacity proportional to the
		weight. (a) Euclidean weights. (b) GDT weights \eqref{eq:edge-length}. GDT weakens the edges that cross
		between the rolls, and roll~A appears as a continuous band.}
	\label{fig:rolls-spring}
\end{figure}

\paragraph{Classes that are distinct manifolds.}
On the two rolls, GDT does what the theory predicts. An edge between rolls crosses the gap in the
direction normal to both sheets, so it leaves the estimated tangent space and is stretched (median factor
$1.22$), whereas edges within a roll keep their length (median factor $1.04$). The weight carried by
inter-roll edges falls from $3.3\%$ to $1.4\%$, and the class separation of the layout improves
($5$-NN accuracy from $86.5\%$ to $93.6\%$; Figure~\ref{fig:rolls-spring}). The effect is moderate rather
than complete because the kernel radius ($h=5.8$) exceeds the gap: some GDT neighbourhoods reach the
other roll through the very edges that cross the gap, which adds a normal component to the tensors (third
eigenvalue of $\Ph_i$ around $0.2$ instead of $0$). With $c_h=1.5$ ($h=4.3$) the results are similar
(weight $1.8\%$, accuracy $94.1\%$). Spectral clustering into two groups fails on both graphs (ARI
$\approx0$): the cheapest two-way cut halves each long roll rather than separating them, and reweighting
the edges does not change this.

\begin{figure}[t]
	\centering
	\includegraphics[width=\textwidth]{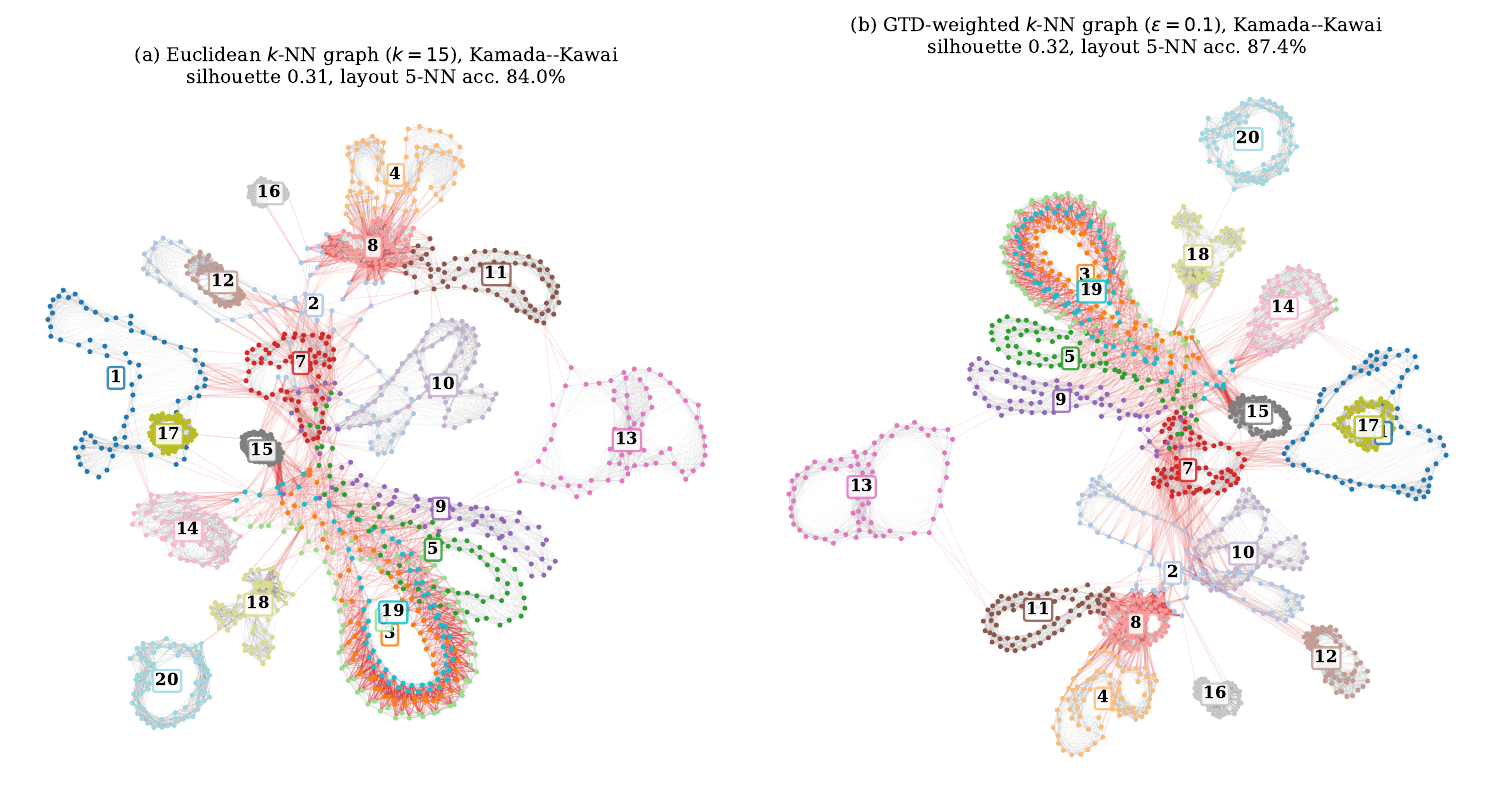}
	\caption{Kamada--Kawai layouts of the COIL-20 graph ($k=15$, three components joined by their two shortest
		edges), initialized with the classical MDS of the shortest-path distances. Numbers identify the $20$
		objects; colours and edge styles as in Figure~\ref{fig:rolls-spring}. (a) Euclidean edge lengths.
		(b) GDT edge lengths ($c_h=1.5$, $\varepsilon=0.1$).}
	\label{fig:coil-kk}
\end{figure}

COIL-20 illustrates the conditions under which the effect appears on real data. Its $k$-NN graph is
connected only for $k=69$, at which point $48\%$ of the edges join different objects and a kernel
neighbourhood contains more images than an object has views, so we kept $k=15$ (three components, $16.8\%$
inter-object edges) and joined the components by their two shortest edges, of length close to the median
$k$-th neighbour distance. With the default $c_h=2$, a GDT neighbourhood still contains $47$ of the $72$
views of an object, almost two thirds of its closed curve, which violates the condition $h\ll\tau$ of
Section~\ref{sec:theory}. The tensors are then not local, and the graph-level indicators do not improve
(weight $6.9\%$, ARI $0.701$). With $c_h=1.5$, the smallest value of the grid $\{1,1.25,1.5\}$ for which every image has a
neighbour within the kernel radius, and within the range recommended for strongly curved data, all
indicators improve: the ARI rises from $0.742$ to $0.770$, the layout silhouette from $0.50$ to $0.56$ and the layout
accuracy from $86.5\%$ to $88.9\%$. Because a few objects become almost detached once their connecting
edges are stretched, the spring layout pushes them to the periphery and is hard to read; the
Kamada--Kawai layout \cite{kamada1989algorithm}, which uses the edge lengths directly as distances and
was initialized with the classical MDS of the shortest-path distances, gives a faithful picture
(Figure~\ref{fig:coil-kk}). Each object appears as the closed curve it is, the class silhouette of the
shortest-path distances themselves increases from $0.35$ to $0.39$, and the $5$-NN accuracy of this
layout from $84.0\%$ to $87.4\%$, at the same quality of fit (normalized stress $0.25$ and $0.24$).

\begin{figure}[t]
	\centering
	\includegraphics[width=\textwidth]{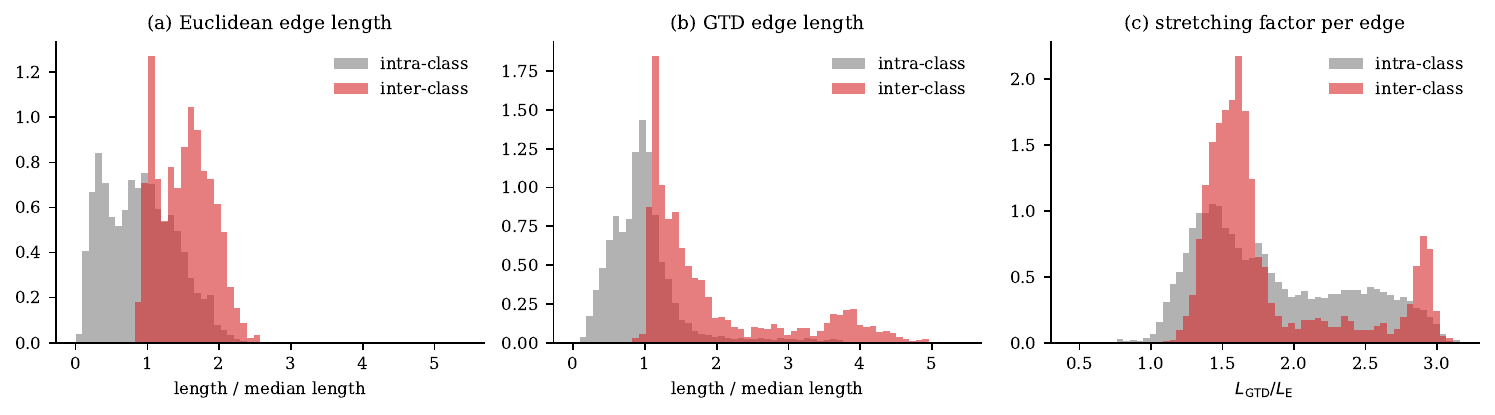}
	\caption{Edge lengths of the COIL-20 graph. (a)--(b) Euclidean and GDT lengths divided by their medians,
		for intra- and inter-object edges. (c) Stretching factor $L^{\mathrm{GDT}}_{ij}/L^{\mathrm{E}}_{ij}$; the
		mode of inter-object edges near $2.9$ approaches the limit $1/\sqrt{\varepsilon}=3.16$ of displacements
		normal to the estimated tangent space.}
	\label{fig:coil-edges}
\end{figure}

Figure~\ref{fig:coil-edges} shows that two distinct mechanisms are at work. The intra-object edges that
are stretched the most are very short (median $0.25$ times the median edge length) and belong mostly to
objects that look almost the same from every angle (objects $12$, $15$, $16$ and $17$); for intra-object
edges the stretching factor decreases with the Euclidean length (correlation $-0.79$ between their
logarithms). This is the normalization of the local sampling scale already seen in
Theorem~\ref{thm:density}: a tiny step on a slowly varying curve is measured against an equally small
local ruler. The inter-object edges that are stretched the most are, on the contrary, long ones (median
$2.03$ times the median length; correlation $+0.59$), and a distinct group of them is stretched by about
$2.9$, close to the limit for purely normal displacements. These are the edges that leave the curve of
an object. As a consequence, the median stretching factors of the two types of edges are similar ($1.72$
and $1.62$), yet among edges of equal Euclidean length the GDT length identifies inter-object edges much
better: in the third quartile of Euclidean lengths the AUC rises from $0.46$, no better than chance, to
$0.78$, and the length-stratified AUC of Table~\ref{tab:graph-summary} from $0.60$ to $0.74$.

\paragraph{Classes that touch along common tangent directions.}
On the remaining datasets, the effect of GDT depends on the level at which it is measured. At the edge
level, GDT adds information whenever the neighbourhoods contain enough samples: on the digits and on
MNIST the length-stratified AUC rises from $0.64$ to $0.76$ and from $0.54$ to $0.69$, and the overall AUC
increases as well. On MNIST the most visible change is again a normalization of scale: $92\%$ of the
Euclidean edges shorter than $0.65$ times the median join two images of the digit~$1$, which differ in a
few pixels, and these edges are the most stretched by GDT, so that the densest class no longer dominates
the graph. On wine and iris, with $57$ and $53$ neighbours per tensor for $\hat d=6$ and $3$, the tensors
are noisy (sampling error of order $1/\sqrt m\approx0.13$, Theorem~\ref{thm:consistency}) and the edge-level
gain is marginal or absent. At the graph level, the picture is different. On all four datasets the share
of weight on inter-class edges does not decrease and the spectral clustering ARI is unchanged or slightly
lower; the spring layouts change only locally (classes become more compact, and on MNIST the class
separation of the layout improves slightly, silhouette $0.044\to0.064$). The reason is visible in the
stretching factors: inter-class edges are not stretched more than intra-class ones (medians $1.59$ versus
$1.71$ on the digits, $1.77$ versus $1.80$ on MNIST, $1.43$ versus $1.54$ on wine, $1.25$ versus $1.31$ on
iris). Where two classes touch, a GDT neighbourhood contains both of them, and the displacement between
them lies in the estimated tangent space. The direction information that GDT adds concerns a minority of
inter-class edges and is not enough to cut the interfaces between classes.

\paragraph{Summary.}
GDT changes a $k$-NN graph in two ways. It always equalizes the local scale of the graph, lengthening the
edges of densely sampled or slowly varying regions, which compacts classes and removes the dominance of
the densest ones. In addition, it lengthens the edges that leave the local tangent space; this makes
a visible difference at the graph level only when classes are distinct manifolds that meet across
normal directions, as on the two rolls and on COIL-20, and only when the kernel neighbourhoods are local
compared with the curvature and with the gaps between manifolds ($h\ll\tau$). When classes touch along
common tangent directions, an unsupervised local metric cannot separate them, because the boundary
between them is not a geometric feature of the data. Exploiting the GDT tensors for class separation
then requires label information, for example by using them as a geometric prior in supervised or
semi-supervised metric learning \cite{weinberger2009distance,zhou2004learning}.

\subsection{Summary and practical recommendations}\label{subsec:recommendations}

The experiments confirm the theory down to its constants: the bias coefficients, the shape of every
block on the torus, the density contamination of the unnormalized estimator, the convergence rate and
the size of the sampling error. They also reveal two effects that the asymptotic analysis treats as
lower order. Graph distortion uniformly contracts the tensor scale (about $1$--$1.5\%$ for $k=30$--$40$
in $d=2$), more so in higher dimension and under ambient noise. And the term $H_xH_x^\top$ makes the
uncentred tensor a poor tangent estimator when $|H|h$ is large. In practice:
\begin{itemize}
	\item use the \textbf{centred} tensor for tangent spaces and the \textbf{uncentred} one when the metric
	(diffusion) tensor itself is needed;
	\item choose $k$ large enough to keep graph distortion small ($20$--$40$), and check that the median
	tangent eigenvalue is close to $1$;
	\item prefer $c_h\approx1$--$1.5$ on strongly curved data and $c_h\approx2$--$3$ on mildly curved data;
	\item with ambient noise in high dimension, denoise first or switch to the Euclidean kernel (GDT-E)
	when $D\sigma^2$ is comparable to the squared graph resolution, unless the data are folded;
	\item in high intrinsic dimension ($d\gtrsim5$), trust the dimension rule only with large samples.
\end{itemize}

\section{Using GDT in machine learning pipelines}\label{sec:applications}

GDT turns a point cloud into a field of local rulers, which can be plugged into any method that relies
on neighbourhoods.
\begin{itemize}
	\item \textbf{Nearest neighbours and metric learning.} The tensors define local Mahalanobis metrics
	and tangent distances without labels, as in the digits experiment
	\cite{simard1998transformation,weinberger2009distance,bellet2013survey}.
	\item \textbf{Graph-based learning.} Edge weights can be made anisotropic, favouring diffusion along
	the manifold rather than across it, in label propagation \cite{zhu2003semi,zhou2004learning}, spectral
	clustering, minimum-spanning-tree clustering such as Genie \cite{gagolewski2016genie}, and graph neural
	networks \cite{bronstein2017geometric}. For an edge $(i,j)$, a natural length is the trapezoidal rule
	$\frac12\big(\sqrt{\delta^{\top}\widehat G_i\delta}+\sqrt{\delta^{\top}\widehat G_j\delta}\big)$
	with $\delta=\varphi(x_j)-\varphi(x_i)$.
	\item \textbf{Diagnosing embeddings.} The push-forward construction (Section~\ref{subsec:pushforward})
	shows where an embedding produced by ISOMAP, t-SNE, UMAP or an autoencoder stretches, compresses or
	shears the data, and can be used to correct distances computed in the embedding
	\cite{perraultjoncas2013nonlinear,arvanitidis2018latent}.
	\item \textbf{Curvature and anomaly detection.} The normal energy $\operatorname{tr}(P^\perp\Ph_i)$,
	the deviation of the tangent eigenvalues from $1$, and the local dimension estimates are natural
	indicators of curvature, outliers and departures from the manifold hypothesis; by
	Theorem~\ref{thm:bias} they are explicit functions of the second fundamental form
	\cite{little2017multiscale,levada_mecuco}.
	\item \textbf{Representations of neural networks.} Applied to the activations of a network or to the
	latent codes of a generative model, GDT provides density-invariant local geometry for geodesic
	interpolation, curvature analysis and regularization \cite{arvanitidis2018latent,hauberg2012geometric}.
\end{itemize}

\section{Conclusions}\label{sec:conclusion}

We presented Geodesic Diffusion Tensor, an algorithm that estimates the Riemannian metric tensor at
every sample of a point cloud as the normalized second moment of a short random step on the data. The
step follows graph geodesics, so it does not jump across folds; it is corrected for the sampling
density by an $\alpha=1$ normalization, so densely sampled regions do not bias it; and it is scaled by
a known kernel constant, so the tensor has an absolute scale. The algorithm is a few lines of code,
needs one truncated Dijkstra search and one small SVD per sample, and runs in any ambient dimension.

Three simple results explain why it works: the estimate does not depend on the sampling density, its
systematic error is an explicit curvature term $h^2B(x)$, and it is uniformly consistent with explicit
rates in which the ambient dimension enters only through $\log D$. The experiments recovered the
predicted constants within a few percent, showed that GDT remains accurate on folded manifolds where
Euclidean estimators fail, and showed that it outperforms local PCA on high-dimensional image manifolds,
especially under non-uniform sampling. They also exposed its limitations: graph geodesics contract the
tensor scale slightly and are fragile under high-dimensional noise, and the dimension rule needs
samples that are large relative to $d$.

Several directions follow. On the algorithmic side: noise-robust graph geodesics, adaptive and
graph-smoothed bandwidths with guarantees, manifolds with boundary, bias correction by Richardson
extrapolation, and GPU implementations for very large datasets. On the application side: anisotropic
graph weights for clustering and semi-supervised learning, curvature estimators obtained by inverting
the bias expansion, and the analysis of learned representations. We hope that GDT will help bring
local Riemannian geometry into everyday data-driven methods.

\section*{Funding}
Alexandre L. M. Levada thanks CNPq (National Council for Scientific and Technological Development) for the financial support through grant 301432/2025-2. This study was also financed in part by the Coordena\c{c}\~ao de Aperfei\c{c}oamento de Pessoal de N\'ivel Superior (CAPES) - Finance Code 001.

\section*{Code availability}
The complete Python source code to generate the results described in this paper can be found at
\url{https://github.com/alexandrelevada/GDTML}.

\begin{appendices}
	
	\section{Geometric background and standing assumptions}\label{app:geometry}
	
	\paragraph{Notation.}
	$|\cdot|$ and $\langle\cdot,\cdot\rangle$ are the Euclidean norm and inner product, $\|\cdot\|$ is the
	operator norm, and $\mathbb{S}^D_+$ is the cone of $D\times D$ positive semi-definite matrices. For
	$A\in\mathbb{S}^D_+$ with eigenpairs $(\lambda_r,v_r)$ in decreasing order,
	$\Pi_d(A)=\sum_{r\le d}\lambda_rv_rv_r^{\top}$ is its best rank-$d$ approximation. An event holds
	\emph{with high probability} (w.h.p.) if its probability is at least $1-Cn^{-2}$; this survives union
	bounds over all samples.
	
	$T_x\M$ and $N_x\M$ are the tangent and normal spaces, $P_x$ the orthogonal projector onto $T_x\M$ and
	$P_x^\perp=I_D-P_x$. The metric $g$ is induced by $\R^D$; $d_\M$ is the geodesic distance, $\exp_x$ the
	exponential map, $\operatorname{inj}(\M)$ the injectivity radius, $dV$ the volume measure and
	$B_\M(x,r)$ the geodesic ball. The \emph{second fundamental form}
	$\II_x:T_x\M\times T_x\M\to N_x\M$ is the normal component of the derivative of tangent fields; it
	measures how quickly $\M$ bends away from its tangent space. $\mathrm{Ric}_x$ and
	$S(x)=\operatorname{tr}\mathrm{Ric}_x$ are the Ricci tensor and the scalar curvature. For
	$f\in C^2(\M)$, $\nabla f$, $\nabla^2f$ and $\Delta f=\operatorname{tr}\nabla^2f$ are the gradient,
	Hessian and Laplace--Beltrami operator.
	
	\begin{definition}[Reach {\cite{federer1959curvature}}]\label{def:reach}
		The \emph{reach} $\tau$ of $\M$ is the infimum of the distances from $\M$ to the set of points of $\R^D$
		that have at least two nearest points on $\M$.
	\end{definition}
	
	\begin{proposition}[Consequences of positive reach]\label{prop:reach}
		Let $\M$ be compact with reach $\tau>0$. Then (i) $\sup_{|v|=1}|\II_x(v,v)|\le1/\tau$
		\cite[Prop.~6.1]{niyogi2008finding}; (ii) $\operatorname{inj}(\M)\ge\pi\tau$ (see, e.g.,
		\cite{aamari2019estimating}); and (iii) for $|x-y|<2\tau$,
		$|x-y|\le d_\M(x,y)\le2\tau\arcsin\!\big(|x-y|/(2\tau)\big)$ \cite{boissonnat2019reach}.
	\end{proposition}
	
	\paragraph{Standing assumptions.}
	\begin{enumerate}[label=\textbf{(A\arabic*)}]
		\item \textbf{Geometry.} $\M\subset\R^D$ is a compact, connected, boundaryless, smooth embedded
		submanifold of dimension $d\ge1$ with reach $\tau>0$.
		\item \textbf{Sampling.} $x_1,\dots,x_n$ are i.i.d., noise-free, with density $p\in C^3(\M)$ with respect
		to $dV$, $0<p_{\min}\le p\le p_{\max}$.
		\item \textbf{Kernel.} $K$ is non-increasing, Lipschitz (constant $L_K$), $\operatorname{supp}K\subset[0,1]$
		and $K(0)>0$.
		\item \textbf{Regime.} As $n\to\infty$: (a) $k/\log n\to\infty$, $k/n\to0$; (b) $h\to0$ and
		$(k/n)^{1/d}\ll h$; (c) $nh^d/\log n\to\infty$; (d) for variable bandwidths, w.h.p.\
		$\max_i|h_i/h-1|\le\eta_n\to0$.
	\end{enumerate}
	Condition (c) follows from (a)--(b), and (d) is void for a fixed bandwidth ($\eta_n=0$). Kernels with
	unbounded support, such as the Gaussian, can be handled by truncation at an exponentially small cost.
	For simplicity the main text uses a fixed bandwidth; all results below hold with $\lambda_n$ replaced
	by $\lambda_n+\eta_n$ for graph-smoothed bandwidths (Appendix~\ref{app:practical}).
	
	\paragraph{Normal coordinates and local expansions.}
	For $0<r<\operatorname{inj}(\M)$, $\exp_x$ maps the ball of radius $r$ of $T_x\M\cong\R^d$
	diffeomorphically onto $B_\M(x,r)$. We write $dV(\exp_xu)=\theta_x(u)\,du$.
	
	\begin{lemma}[Radial structure]\label{lem:radial}
		If $|u|<\operatorname{inj}(\M)$, then $d_\M(x,\exp_xu)=|u|$ \cite[Prop.~6.11]{lee2018introduction}.
	\end{lemma}
	
	In normal coordinates, a kernel evaluated on $d_\M$ is therefore an exactly isotropic kernel
	$K(|u|^2/h^2)$ on $\R^d$. This is the main technical advantage of geodesic kernels.
	
	\begin{proposition}[Local expansions]\label{prop:expansions}
		Under (A1)--(A2) there is $C>0$ such that, for all $x\in\M$ and $u\in T_x\M$ with $|u|<\pi\tau$,
		\begin{align}
			\exp_x(u)-x&=u+\tfrac12\II_x(u,u)+\mathcal{O}(|u|^3),\label{eq:exp-exp}\\
			|\exp_x(u)-x|^2&=|u|^2-\tfrac1{12}|\II_x(u,u)|^2+\mathcal{O}(|u|^5),\label{eq:chord-exp}\\
			\theta_x(u)&=1-\tfrac16\mathrm{Ric}_x(u,u)+\mathcal{O}(|u|^3),\label{eq:vol-exp}\\
			p(\exp_xu)&=p(x)+\langle\nabla p(x),u\rangle+\tfrac12\nabla^2p(x)(u,u)+\mathcal{O}(|u|^3),\label{eq:dens-exp}
		\end{align}
		with constants uniform in $x$.
	\end{proposition}
	
	\begin{proof}
		Let $\gamma(t)=\exp_x(tu)$. Since $\gamma$ is a geodesic, its acceleration in $\R^D$ is normal:
		$\gamma''=\II_\gamma(\gamma',\gamma')$. Taylor's formula gives \eqref{eq:exp-exp}. Differentiating
		$\langle\gamma',\gamma''\rangle\equiv0$ gives $\langle u,\gamma'''(0)\rangle=-|\II_x(u,u)|^2$, and expanding
		$|\gamma(1)-x|^2$ to fourth order yields
		$|u|^2+\frac14|\gamma''(0)|^2+\frac13\langle u,\gamma'''(0)\rangle+\mathcal{O}(|u|^5)$, which is
		\eqref{eq:chord-exp}. Expansion \eqref{eq:vol-exp} is classical \cite{gray1974volume}, and
		\eqref{eq:dens-exp} is Taylor's formula along $\gamma$. Uniformity follows from compactness.
	\end{proof}
	
	Expansion \eqref{eq:chord-exp} also shows what a Euclidean kernel would do: chords are shorter than arcs
	by $\frac1{12}|\II_x(u,u)|^2$, so a Euclidean kernel over-weights neighbours in strongly curved
	directions. A geodesic kernel avoids this distortion.
	
	\begin{lemma}[Isotropic moments]\label{lem:moments}
		For $h>0$, $\int K(|u|^2/h^2)du=m_0h^d$, $\int K(|u|^2/h^2)uu^{\top}du=m_2h^{d+2}I_d$,
		$\int K(|u|^2/h^2)u_au_bu_cu_e\,du=m_4h^{d+4}(\delta_{ab}\delta_{ce}+\delta_{ac}\delta_{be}+\delta_{ae}\delta_{bc})$,
		and all moments of odd order vanish. For $K(t)=(1-t)_+$, $c_K=1/(d+4)$ and $\rho_K=1/(d+6)$.
	\end{lemma}
	
	\begin{proof}
		Substitute $u=hv$. Odd moments vanish by symmetry. Rotation invariance forces the second- and
		fourth-moment tensors to be multiples of $I_d$ and of the symmetrized identity, and taking traces
		identifies the constants. For $K(t)=(1-t)_+$, polar coordinates give
		$\int|v|^{2j}K(|v|^2)dv=|S^{d-1}|\int_0^1r^{2j+d-1}(1-r^2)dr=|S^{d-1}|\frac{2}{(2j+d)(2j+d+2)}$,
		from which $c_K=\frac{1}{d}\frac{d(d+2)}{(d+2)(d+4)}=\frac1{d+4}$ and, similarly, $\rho_K=\frac1{d+6}$.
	\end{proof}
	
	\begin{definition}[Population quantities]\label{def:population}
		For fixed $h$ let $K_h(x,y)=K(d_\M(x,y)^2/h^2)$, let
		\begin{equation}\label{eq:qh}
			q_h(x)=\int_\M K_h(x,y)\,p(y)\,dV(y)
		\end{equation}
		be the population degree, $K_h^{(1)}(x,y)=K_h(x,y)/(q_h(x)q_h(y))$, and
		\begin{equation}\label{eq:population-tensor}
			P_h(x)=\frac{1}{c_Kh^2}\,
			\frac{\int_\M K_h^{(1)}(x,y)(y-x)(y-x)^{\top}p(y)\,dV(y)}{\int_\M K_h^{(1)}(x,y)p(y)\,dV(y)} .
		\end{equation}
		The \emph{volume tensor} is the same object for the uniform measure:
		\begin{equation}\label{eq:volume-tensor}
			\bar P_h(x)=\frac{1}{c_Kh^2}\,
			\frac{\int K_h(x,y)(y-x)(y-x)^{\top}dV(y)}{\int K_h(x,y)\,dV(y)}.
		\end{equation}
	\end{definition}
	
	\begin{proposition}[Expansion of the kernel density]\label{prop:density}
		Under (A1)--(A3) and $0<h\le h_0<\pi\tau$, uniformly in $x$,
		\begin{equation}\label{eq:qh-expansion}
			q_h(x)=m_0h^dp(x)+m_2h^{d+2}\big[\tfrac12\Delta p(x)-\tfrac16S(x)p(x)\big]+\mathcal{O}(h^{d+3}).
		\end{equation}
	\end{proposition}
	
	\begin{proof}
		Since $\operatorname{supp}K\subset[0,1]$ and $h<\operatorname{inj}(\M)$, Lemma~\ref{lem:radial} gives
		$q_h(x)=\int_{|u|\le h}K(|u|^2/h^2)\,p(\exp_xu)\,\theta_x(u)\,du$. Insert
		\eqref{eq:vol-exp}--\eqref{eq:dens-exp}. The linear term vanishes by Lemma~\ref{lem:moments}, the
		quadratic terms give $m_2h^{d+2}(\frac12\Delta p-\frac16pS)$, and the remainder is
		$\mathcal{O}(\int_{|u|\le h}|u|^3du)=\mathcal{O}(h^{d+3})$.
	\end{proof}
	
	\section{Graph geodesics and consistency of the graph kernel}\label{app:graph}
	
	Let $\varepsilon_n^-=\min_ir_k(x_i)$, $\varepsilon_n^+=\max_ir_k(x_i)$, and let
	$\delta_n=\sup_{x\in\M}\min_id_\M(x,x_i)$ be the largest hole in the sample.
	
	\begin{proposition}[Graph approximation of geodesics]\label{prop:graph-geodesics}
		Assume (A1), (A2) and (A4)(a). W.h.p., $\varepsilon_n^\pm\asymp(k/n)^{1/d}$ and
		$\delta_n\lesssim(\log n/n)^{1/d}$, $G_n$ is connected, and for all $i,j$
		\begin{equation}\label{eq:graph-geodesics}
			(1-\lambda_n)\,d_\M(x_i,x_j)\le d_G(x_i,x_j)\le(1+\lambda_n)\,d_\M(x_i,x_j),
			\qquad
			\lambda_n\lesssim\Big(\frac{\log n}{k}\Big)^{1/d}+\Big(\frac{k}{n}\Big)^{2/d}\to0.
		\end{equation}
	\end{proposition}
	
	\begin{proof}[Sketch]
		Since $p$ is bounded above and below, the probability of a ball of radius $r$ is of order $r^d$; Chernoff
		and union bounds give the radii and the fill distance (see, e.g., \cite{calder2022improved}). With
		$\lambda_n=\max\{4\delta_n/\varepsilon_n^-,(\varepsilon_n^+)^2/(24\tau^2)\}$,
		\eqref{eq:graph-geodesics} is \cite[Main Theorem A]{bernstein2000graph}.
	\end{proof}
	
	\begin{corollary}[Kernel perturbation]\label{cor:kernel-perturbation}
		If $K$ satisfies (A3) and $\lambda_n\le\frac12$, then
		$|K(d_G^2/h^2)-K(d_\M^2/h^2)|\le12L_K\lambda_n\mathbf 1\{d_\M\le2h\}$.
	\end{corollary}
	
	\begin{proof}
		By \eqref{eq:graph-geodesics}, $|d_G^2-d_\M^2|\le3\lambda_nd_\M^2$, and a nonzero kernel value forces
		$d_\M\le h/(1-\lambda_n)\le2h$. The Lipschitz property concludes.
	\end{proof}
	
	To compare GDT with its population version we use an oracle that knows the true geodesic distance, the
	fixed bandwidth and the true density:
	\begin{equation}\label{eq:oracle}
		a^*_{ij}=\frac{K_h(x_i,x_j)}{q_h(x_j)},\qquad
		w^*_{ij}=\frac{a^*_{ij}}{\sum_{l\ne i}a^*_{il}},\qquad
		\Ph^*_i=\frac{1}{c_Kh^2}\sum_{j\ne i}w^*_{ij}(x_j-x_i)(x_j-x_i)^{\top}.
	\end{equation}
	Let $\beta_n=\sqrt{\log(nD)/(nh^d)}+\lambda_n+\eta_n$.
	
	\begin{theorem}[Uniform consistency of the graph kernel]\label{thm:kernel}
		There are $C>0$ and $n_0$ such that, for $n\ge n_0$, w.h.p.:
		(i) $|K_{ij}-K_h(x_i,x_j)|\le C(\lambda_n+\eta_n)\mathbf 1\{d_\M(x_i,x_j)\le3h\}$ for all $i\ne j$;
		(ii) $\max_i|\hat q_i/(n-1)-q_h(x_i)|\le Ch^d\beta_n$; in particular $\min_i\hat q_i>0$;
		(iii) $\max_i\sum_{j\ne i}|w_{ij}-w^*_{ij}|\le C\beta_n$.
	\end{theorem}
	
	\begin{proof}
		Choose $n_0$ so that $\lambda_n\le\frac12$ and $\eta_n\le\frac14$ w.h.p.; then
		$h_{ij}\in[(1-\eta_n)h,(1+\eta_n)h]$, where $h_{ij}=h$ for a fixed bandwidth.
		
		(i) A nonzero kernel value forces $d_\M\le(1+\eta_n)h/(1-\lambda_n)\le3h$. Split
		$K_{ij}-K_h=[K(d_G^2/h_{ij}^2)-K(d_\M^2/h_{ij}^2)]+[K(d_\M^2/h_{ij}^2)-K(d_\M^2/h^2)]$. As in
		Corollary~\ref{cor:kernel-perturbation} the first bracket is at most $48L_K\lambda_n$, and, since
		$|h^2/h_{ij}^2-1|\le4\eta_n$, the second is at most $36L_K\eta_n$.
		
		(ii) Let $\tilde q_i=\sum_{j\ne i}K_h(x_i,x_j)$. By Lemma~\ref{lem:loo}, conditionally on $x_i$ it is a
		sum of $n-1$ i.i.d.\ terms bounded by $K(0)$, with mean $q_h(x_i)$ and variance at most $Ch^d$.
		Bernstein's inequality with $t=Ch^d\sqrt{\log n/(nh^d)}$ and a union bound over $i$ give
		$|\tilde q_i/(n-1)-q_h(x_i)|\le Ch^d\sqrt{\log n/(nh^d)}$. The same argument gives, uniformly in $i$,
		$cnh^d\le N_i(r_0)\le N_i(3)\le Cnh^d$ for $N_i(r)=\#\{j:d_\M(x_i,x_j)\le rh\}$, where $K\ge K(0)/2$ on
		$[0,r_0^2]$. Combined with (i), $|\hat q_i-\tilde q_i|\le C(\lambda_n+\eta_n)N_i(3)\le C(\lambda_n+\eta_n)nh^d$.
		Positivity follows from $q_h\ge\frac12m_0p_{\min}h^d$ (Proposition~\ref{prop:density}).
		
		(iii) Let $a_{ij}=K_{ij}/(\hat q_j/(n-1))$, so $w_{ij}=a_{ij}/\sum_la_{il}$. Since $q_h$ and
		$\hat q_j/(n-1)$ are bounded below by $ch^d$, (i)--(ii) give $|a_{ij}-a^*_{ij}|\le Ch^{-d}\beta_n$ on
		$\{d_\M\le3h\}$ and $0$ otherwise. Hence $\sum_j|a_{ij}-a^*_{ij}|\le Cn\beta_n$, while
		$\sum_la^*_{il}\ge cn$. For nonnegative vectors,
		$\|a/\|a\|_1-b/\|b\|_1\|_1\le2\|a-b\|_1/\|b\|_1$, which proves (iii).
	\end{proof}
	
	In words: the weights computed on the graph differ from the ideal intrinsic weights by
	$\mathcal{O}(\beta_n)$ in $\ell^1$, so every conclusion about an idealized, intrinsically defined
	estimator transfers to the computable one at the price of an additive $\mathcal{O}(\beta_n)$.
	
	\section{Proof of Theorem~\ref{thm:density} and the unnormalized estimator}\label{app:density}
	
	\begin{proof}[Proof of Theorem~\ref{thm:density}]
		In \eqref{eq:population-tensor} the factor $q_h(x)^{-1}$ cancels, so $P_h(x)$ is a
		$K_h(x,\cdot)$-weighted average with respect to $\varrho\,dV$, $\varrho=p/q_h$. By
		Proposition~\ref{prop:density}, $m_0h^d\varrho=1-c_Kh^2\psi+r_h$ with
		$\psi=\frac{\Delta p}{2p}-\frac S6$ Lipschitz and $|r_h|\le Ch^3$. On $B_\M(x,h)$ we thus have
		$m_0h^d\varrho(y)=(1-c_Kh^2\psi(x))(1+\zeta_x(y))$ with $|\zeta_x|\le Ch^3$. The constant factor
		cancels in the weighted average. With $M(y)=(y-x)(y-x)^{\top}$, $\|M\|\le h^2$ on the support,
		$\mathcal{N}=\int K_hM\,dV$ and $\mathcal{D}=\int K_h\,dV$,
		\[
		c_Kh^2P_h(x)=\frac{\mathcal{N}+\int K_h\zeta_xM\,dV}{\mathcal{D}+\int K_h\zeta_x\,dV},
		\]
		and the two perturbations are bounded by $Ch^5\mathcal{D}$ and $Ch^3\mathcal{D}$. Since
		$\|\mathcal{N}\|\le h^2\mathcal{D}$, $\|c_Kh^2(P_h-\bar P_h)\|\le Ch^5$, i.e.\
		$\|P_h-\bar P_h\|\le Ch^3$.
	\end{proof}
	
	\begin{remark}[Without normalization]\label{rem:alpha0}
		Let $P^{(0)}_h$ use the weights $K_h(x,y)p(y)$ ($\alpha=0$). A computation analogous to the proof of
		Theorem~\ref{thm:bias} gives
		\begin{align}
			P^{(0)}_h-\bar P_h&=h^2\Big[\tfrac{\rho_K-c_K}{2}\tfrac{\Delta p}{p}P_x+\rho_K\tfrac{\nabla^2p}{p}
			+\tfrac{\rho_K}{2}(\Gamma_x+\Gamma_x^{\top})\Big]+\mathcal{O}(h^3),
			\\
			\Gamma_x&=gH_x^{\top}+2\textstyle\sum_be_b\,\II_x(g,e_b)^{\top},
		\end{align}
		with $g=\nabla\log p(x)$. This term is nonzero in general (for a curve, $\Gamma_x=3gH_x^{\top}$): the
		density gradient $g$ couples with the curvature and tilts the tensor at order $h^2$.
	\end{remark}
	
	\section{Proof of Theorem~\ref{thm:bias} and consequences}\label{app:bias}
	
	Fix $x$ and an orthonormal basis $\{e_a\}$ of $T_x\M$. The mean curvature vector and the four matrices
	used in Theorem~\ref{thm:bias} are
	\begin{align}
		H_x&=\textstyle\sum_a\II_x(e_a,e_a),\qquad
		\mathcal{A}_x=\sum_{a,f}\langle\II_x(e_a,e_f),H_x\rangle e_ae_f^{\top},\nonumber\\
		\mathcal{Q}_x&=\sum_{a,f,b}\langle\II_x(e_a,e_b),\II_x(e_f,e_b)\rangle e_ae_f^{\top},\qquad
		\mathcal{W}_x=\textstyle\sum_{a,b}\II_x(e_a,e_b)\II_x(e_a,e_b)^{\top},\label{eq:H}\\
		\Xi_x&=\textstyle\sum_ae_a\big(\nabla^{\perp}_{e_a}H\big)(x)^{\top},\nonumber
	\end{align}
	where $\nabla^\perp$ is the normal connection. $\mathcal{A}_x$ and $\mathcal{Q}_x$ act on tangent
	vectors, $\mathcal{W}_x$ on normal vectors, and $\Xi_x$ couples the two; all are independent of the
	basis. By the Gauss equation, $S=|H_x|^2-\operatorname{tr}\mathcal{Q}_x$.
	
	\begin{proof}[Proof of Theorem~\ref{thm:bias}]
		By Theorem~\ref{thm:density} it suffices to treat $\bar P_h$. Let $\gamma(t)=\exp_x(tu)$. Since
		$\gamma''=\II_\gamma(\gamma',\gamma')$ and $\nabla_{\gamma'}\gamma'=0$, the Weingarten formula gives
		$\gamma'''(0)=-\mathcal{S}_{\II_x(u,u)}u+(\nabla^\perp_u\II)(u,u)$, where
		$\langle\mathcal{S}_\nu v,w\rangle=\langle\II(v,w),\nu\rangle$ is the shape operator. With
		$\II=\II_x(u,u)$,
		\[
		(y-x)(y-x)^{\top}=uu^{\top}+\tfrac12(u\II^{\top}+\II u^{\top})+\tfrac14\II\,\II^{\top}
		+\tfrac16(u\gamma'''^{\top}+\gamma'''u^{\top})+\mathcal{O}(|u|^5).
		\]
		Integrate against $K(|u|^2/h^2)\theta_x(u)du$. Cubic terms vanish, and Lemma~\ref{lem:moments} gives,
		with $\mathcal{R}_x$ the matrix of $\mathrm{Ric}_x$,
		$\int K\,uu^{\top}\mathrm{Ric}_x(u,u)=m_4h^{d+4}(SP_x+2\mathcal{R}_x)$,
		$\int K\,\II\,\II^{\top}=m_4h^{d+4}(H_xH_x^{\top}+2\mathcal{W}_x)$,
		$\int K\,u(-\mathcal{S}_{\II}u)^{\top}=-m_4h^{d+4}(\mathcal{A}_x+2\mathcal{Q}_x)$ and
		$\int K\,u\,((\nabla^\perp_u\II)(u,u))^{\top}=3m_4h^{d+4}\Xi_x$; the last identity uses the Codazzi
		equation, by which $\nabla^\perp\II$ is totally symmetric \cite{lee2018introduction}. The denominator is
		$m_0h^d(1-\frac16c_Kh^2S+\mathcal{O}(h^3))$. Dividing and using the Gauss equation
		$\mathcal{R}_x=\mathcal{A}_x-\mathcal{Q}_x$ yields \eqref{eq:B}.
	\end{proof}
	
	As further checks, for the sphere $S^2(r)$ the theorem gives the tangent block
	$(\frac{c_K}{3}-2\rho_K)h^2r^{-2}P_x$ and the normal eigenvalue $2\rho_Kh^2/r^2$, which agree with
	direct computations and, for $K(t)=(1-t)_+$, give the values $-\frac7{36}h^2$ and $\frac14h^2$ tested in
	Section~\ref{subsec:exp-bias}.
	
	\begin{corollary}[Tangent space and metric]\label{cor:tangent}
		Let $\bar T_h(x)$ be the projector onto the top-$d$ eigenspace of $P_h(x)$. Then
		$\|\Pi_d(P_h(x))-P_x\|\le2h^2\|B(x)\|+\mathcal{O}(h^3)$ and
		$\|\bar T_h(x)-P_x\|\le\rho_Kh^2\|\Xi_x\|+\mathcal{O}(h^3)$.
	\end{corollary}
	
	\begin{proof}
		Since $P_x$ has rank $d$, Eckart--Young gives $\|\Pi_d(A)-A\|\le\|A-P_x\|$, hence the first bound. For the
		second, the spectral gap of $P_h$ is $1-\mathcal{O}(h^2)$, and by the Davis--Kahan theorem
		\cite{davis1970rotation} the rotation is bounded by the off-diagonal block $\frac{\rho_K}{2}h^2\Xi_x^{\top}$
		divided by the gap.
	\end{proof}
	
	\begin{remark}[Centred variant]\label{rem:centred}
		By \eqref{eq:exp-exp}, Lemma~\ref{lem:moments} and Theorem~\ref{thm:density}, the mean step is
		$\mu_h(x)=\frac12c_Kh^2H_x+\mathcal{O}(h^4)$: the walker drifts towards the centre of curvature. Hence
		the covariance of the step satisfies
		$P^{\,\mathrm{ctr}}_h=P_x+h^2(B-\frac{c_K}{4}H_xH_x^{\top})+\mathcal{O}(h^3)$, and centring changes only the
		normal block. For the sphere $S^d(r)$, the normal eigenvalue drops from
		$\frac{d(d+2)}{4(d+6)}\frac{h^2}{r^2}$, which grows with $d$, to $\frac{2d}{(d+4)(d+6)}\frac{h^2}{r^2}$,
		which decreases with $d$. The spectral gap between tangent and normal directions is therefore much
		larger, which explains the experimental advantage of GDT-ctr in Table~\ref{tab:tangent}.
	\end{remark}
	
	\begin{proposition}[Metric of a feature map]\label{prop:pushforward}
		Let $\varphi:\M\to\R^s$ be $C^3$, and let $P_h^\varphi(x)$ be defined as in
		\eqref{eq:population-tensor} with $(y-x)$ replaced by $\varphi(y)-\varphi(x)$. Then, uniformly in $x$,
		$P_h^\varphi(x)=d\varphi_x\,d\varphi_x^{\top}+\mathcal{O}(h^2)$, where $d\varphi_x:T_x\M\to\R^s$ is the
		differential, and the empirical version satisfies the bound of Theorem~\ref{thm:consistency} with
		$h^2\|B\|$ replaced by $Ch^2$. If $d\varphi_x$ is injective, the pseudo-inverse of
		$d\varphi_x\,d\varphi_x^{\top}$ is the metric of $\M$ written in the coordinates $\varphi$.
	\end{proposition}
	
	\begin{proof}
		In normal coordinates, $\varphi(\exp_xu)-\varphi(x)=d\varphi_x u+\frac12 D^2\varphi_x(u,u)+\mathcal{O}(|u|^3)$,
		where $D^2\varphi_x$ collects the second derivatives along geodesics. The outer product is
		$d\varphi_xuu^{\top}d\varphi_x^{\top}$ plus a cubic term, which integrates to zero against the isotropic
		kernel, plus $\mathcal{O}(|u|^4)$. By Lemma~\ref{lem:moments} and Theorem~\ref{thm:density} the leading
		term integrates to $c_Kh^2\,d\varphi_xd\varphi_x^{\top}$, and the remainder is $\mathcal{O}(h^4)$ before
		division by $c_Kh^2$. The stochastic part of the proof of Theorem~\ref{thm:consistency} applies verbatim
		because $|\varphi(y)-\varphi(x)|\le\mathrm{Lip}(\varphi)\,|y-x|$. The last statement is the linear-algebra
		identity of Section~\ref{subsec:manifolds} applied to $A=d\varphi_x$.
	\end{proof}
	
	\section{Proof of Theorem~\ref{thm:consistency}}\label{app:concentration}
	
	\begin{lemma}[Leave-one-out structure]\label{lem:loo}
		Conditionally on $x_i$, the points $\{x_j\}_{j\ne i}$ are i.i.d.\ with density $p$. Hence
		$\sum_{j\ne i}\phi(x_i,x_j)$ is a sum of $n-1$ conditionally i.i.d.\ terms with mean
		$(n-1)\int\phi(x_i,y)p(y)dV(y)$.
	\end{lemma}
	
	\begin{lemma}[Matrix Bernstein inequality {\cite[Thm.~1.4]{tropp2012user}}]\label{lem:matrix-bernstein}
		Let $Y_1,\dots,Y_m$ be independent, centred, symmetric $D\times D$ random matrices with $\|Y_j\|\le R$,
		and $\sigma^2=\|\sum_j\mathbb{E}Y_j^2\|$. Then
		$\mathbb{P}(\|\sum_jY_j\|\ge t)\le2D\exp\!\big(-\tfrac{t^2/2}{\sigma^2+Rt/3}\big)$.
	\end{lemma}
	
	\begin{theorem}[Concentration]\label{thm:concentration}
		There are $C$ and $n_0$ such that, for $n\ge n_0$, w.h.p., $\max_i\|\Ph_i-P_h(x_i)\|\le C\beta_n$.
	\end{theorem}
	
	\begin{proof}
		Write $\Ph_i-P_h=(1-h_i^2/h^2)\Ph_i+(\frac{h_i^2}{h^2}\Ph_i-\Ph^*_i)+(\Ph^*_i-P_h)$ (for a fixed bandwidth
		the first term vanishes). On the support of the weights $|x_j-x_i|\le3h$, so
		$\|\frac{h_i^2}{h^2}\Ph_i\|\le9/c_K$; the first term is $\mathcal{O}(\eta_n)$ and, by
		Theorem~\ref{thm:kernel}(iii), the second is $\mathcal{O}(\beta_n)$. For the third, write
		$\Ph^*_i=\widehat\Sigma_i/\widehat A_i$ with
		$\widehat\Sigma_i=\frac{1}{n-1}\sum_{j\ne i}a^*_{ij}(x_j-x_i)(x_j-x_i)^{\top}/(c_Kh^2)$ and
		$\widehat A_i=\frac1{n-1}\sum_{j\ne i}a^*_{ij}$, whose conditional means $\Sigma$ and $A$ satisfy
		$P_h=\Sigma/A$. The centred summands have norm at most $Ch^{-d}$ and total variance at most
		$C(n-1)h^{-d}$, so Lemma~\ref{lem:matrix-bernstein} gives
		$\mathbb{P}(\|\widehat\Sigma_i-\Sigma\|\ge s\mid x_i)\le2D\exp(-cnh^ds^2)$ for $s\le1$. Taking
		$s=C\sqrt{\log(nD)/(nh^d)}$, applying the same bound to $\widehat A_i$, and taking a union bound over
		$i$ gives the claim, since $A=1+\mathcal{O}(h^2)$ and $\|\Sigma\|\le C$.
	\end{proof}
	
	\begin{proof}[Proof of Theorem~\ref{thm:consistency}]
		By the triangle inequality, Theorem~\ref{thm:concentration}, Theorem~\ref{thm:density} and
		Theorem~\ref{thm:bias}, w.h.p.\ and uniformly in $i$,
		$\|\Ph_i-P_{x_i}\|\le\|\Ph_i-P_h(x_i)\|+\|P_h(x_i)-P_{x_i}\|\le C\beta_n+h^2\|B(x_i)\|+Ch^3$. Since
		$\operatorname{rank}P_{x_i}=d$, the Eckart--Young theorem gives
		$\|\widehat G_i-\Ph_i\|\le\|\Ph_i-P_{x_i}\|$, and the triangle inequality gives the factor $2$. With
		$h\asymp(\log n/n)^{1/(d+4)}$ we have $h^2\asymp(\log n/n)^{2/(d+4)}$ and
		$nh^d\asymp n^{4/(d+4)}(\log n)^{d/(d+4)}$, so
		$\sqrt{\log(nD)/(nh^d)}\lesssim(\log n/n)^{2/(d+4)}$ when $\log D\lesssim\log n$.
	\end{proof}
	
	\section{Practical details}\label{app:practical}
	
	\paragraph{Graph-smoothed bandwidths.}
	A spatially varying bandwidth can adapt GDT to regions of different sampling resolution. Given pilot
	scales $s\in(0,\infty)^n$ with unit mean (for example, $s_i\propto r_k(x_i)$), let $\mathcal{S}$ be the
	row-stochastic averaging operator of $G_n$ (with self-loops), and set $h_i=h(\mathcal{S}^ts)_i$ and
	$h_{ij}=\sqrt{h_ih_j}$ for some $t\in\mathbb{N}$. Each application of $\mathcal{S}$ is a discrete heat
	step that removes abrupt variations, and the geometric mean keeps the kernel symmetric. The kernel
	becomes $K(d_G^2/h_{ij}^2)$ and the normalization uses $c_Kh_i^2$. The analysis holds with the additional
	error $\eta_n=\max_i|h_i/h-1|$ (assumption (A4)(d)).
	
	\paragraph{Self-consistent dimension rule.}
	By Theorems~\ref{thm:bias} and~\ref{thm:concentration}, w.h.p.\ $\Ph_i$ has $d$ eigenvalues in
	$[1-C(h^2+\beta_n),1+C(h^2+\beta_n)]$ and the others in $[0,C(h^2+\beta_n)]$, so counting the eigenvalues
	not smaller than $1/2$ recovers $d$ at every sample. Since $c_K$ depends on $d$, the eigenvalues are
	computed once with $c_K(1)$ and rescaled by $c_K(1)/c_K(d')$ (that is, by $(d'+4)/5$ for $(1-t)_+$);
	the estimate is the largest $d'$ for which the median count is at least $d'$.
	
	\paragraph{Noise and boundaries.}
	The analysis assumes noise-free samples and closed manifolds. Near a boundary, neighbourhoods are
	truncated and odd moments no longer vanish, so the tensor acquires a first-order drift; boundary
	samples can be detected by a large mean step $|\hat\mu_i|/h$. With isotropic noise of variance
	$\sigma^2$ per coordinate, the tensor acquires an isotropic term of about $2\sigma^2/(c_Kh^2)$, every
	graph edge is inflated by about $\sqrt{2D}\,\sigma$, and shortest paths accumulate this inflation; this
	is the failure mode observed in Section~\ref{subsec:exp-benchmark}.
	
\end{appendices}

\bibliography{biblio}

%
%
%

\end{document}